\ifdefined\pdftexversion\pdfoutput=1\fi
\documentclass[journal]{IEEEtran}

\usepackage[table]{xcolor}
\usepackage{booktabs}
\newcolumntype{O}{>{\columncolor{gray!13}}c}
\usepackage{graphicx}
\usepackage{amsmath,amssymb}
\usepackage{url}
\usepackage[hidelinks]{hyperref}

\newcommand{\appref}[1]{Appendix~\ref{#1}}
\newcommand{\tablenote}[1]{\par\vspace{3pt}\noindent\parbox{\linewidth}{\footnotesize\textit{Note:} #1}}
\newcommand{\Vhat}{\widehat{V}}

\begin{document}

\title{Real-Time Volumetric Prediction of Intrinsic Tissue Deformation in 4D Optical Coherence Tomography for Robot Motion Planning}

\author{Guangshen~Ma,~Weijia~Zhao,~Chaoyu~Zhang~and~Mark~Draelos%
\thanks{
G.~Ma and M.~Draelos are with the Robotics Department, University of Michigan, Ann Arbor, MI 48109, USA.
W.~Zhao is with the Department of Mechanical Engineering, University of Michigan, Ann Arbor, MI 48109, USA.
C.~Zhang is with the Department of Electrical and Computer Engineering, University of Michigan, Ann Arbor, MI 48109, USA.
M.~Draelos is also with the Department of Ophthalmology and Visual Sciences, Michigan Medicine, University of Michigan, Ann Arbor, MI 48109, USA.
Corresponding email: guangshe@umich.edu.}
\thanks{
*This work was partially supported by the National Institute of Biomedical Imaging and Bioengineering of the National Institutes of Health under award number DP2 EB039104.
The content is solely the responsibility of the authors and does not necessarily represent the official views of the National Institutes of Health.
}
}

\def\venuehead{}
\markboth{\venuehead}%
{Ma \MakeLowercase{\textit{et al.}}: Real-Time Volumetric Prediction of Intrinsic Tissue Deformation in 4D OCT}

\maketitle

\begin{abstract}
In medical robotics, soft tissue commonly deforms intrinsically during surgery and interventions, for example through respiration, and much of this deformation occurs beneath the surface.
4D optical coherence tomography (OCT), a time series of OCT volumes, captures this volumetric deformation at micrometer resolution, but its sensing delay can make the robot act on an outdated tissue state.
Therefore, we address the research question of whether intrinsic volumetric deformation in 4D OCT can be predicted fast enough for online robot motion planning, by learning to measure the tissue's motion and how it continues.
We propose an AI-guided learning-and-planning framework that measures the motion from past OCT volumes by deformable registration, predicts how that motion continues (constant-velocity extrapolation with a small learned correction), and warps the newest volume into a predicted volume, in which a GPU sampling-based planner, model predictive path integral (MPPI) control, then plans the tool motion under deformation. 
Based on a robotic OCT platform that applies periodic, respiration-inspired loading to \textit{ex vivo} chicken and porcine tissue, we train the model by self-supervision on only the first two loading periods of each specimen, and it then predicts a volume in about $3.2$\,ms.
Over the superficial tissue layer, its predicted 3D motion differs from the true future motion by $0.13$--$0.17$\,mm, and its tissue boundary is $3.4$--$5.2\times$ closer to the truth than that of the delayed volume.
The trained model is then deployed in simulated motion planning on the recorded volumes, where planning on its predictions instead of the delayed volume lowers collisions from $17.5$ to $6.3\,\%$ and raises task success from $50$ to $90\,\%$, close to the $95\,\%$ reached on the true tissue.
These results suggest that acting on a predicted rather than a delayed volume is a promising way to compensate for sensing delay in OCT-guided robotic platforms, image-guided interventions and medical AI perception systems that operate on deforming tissue.
\end{abstract}


\section{Introduction}

\begin{figure}[!t]
\centering
\includegraphics[width=\columnwidth]{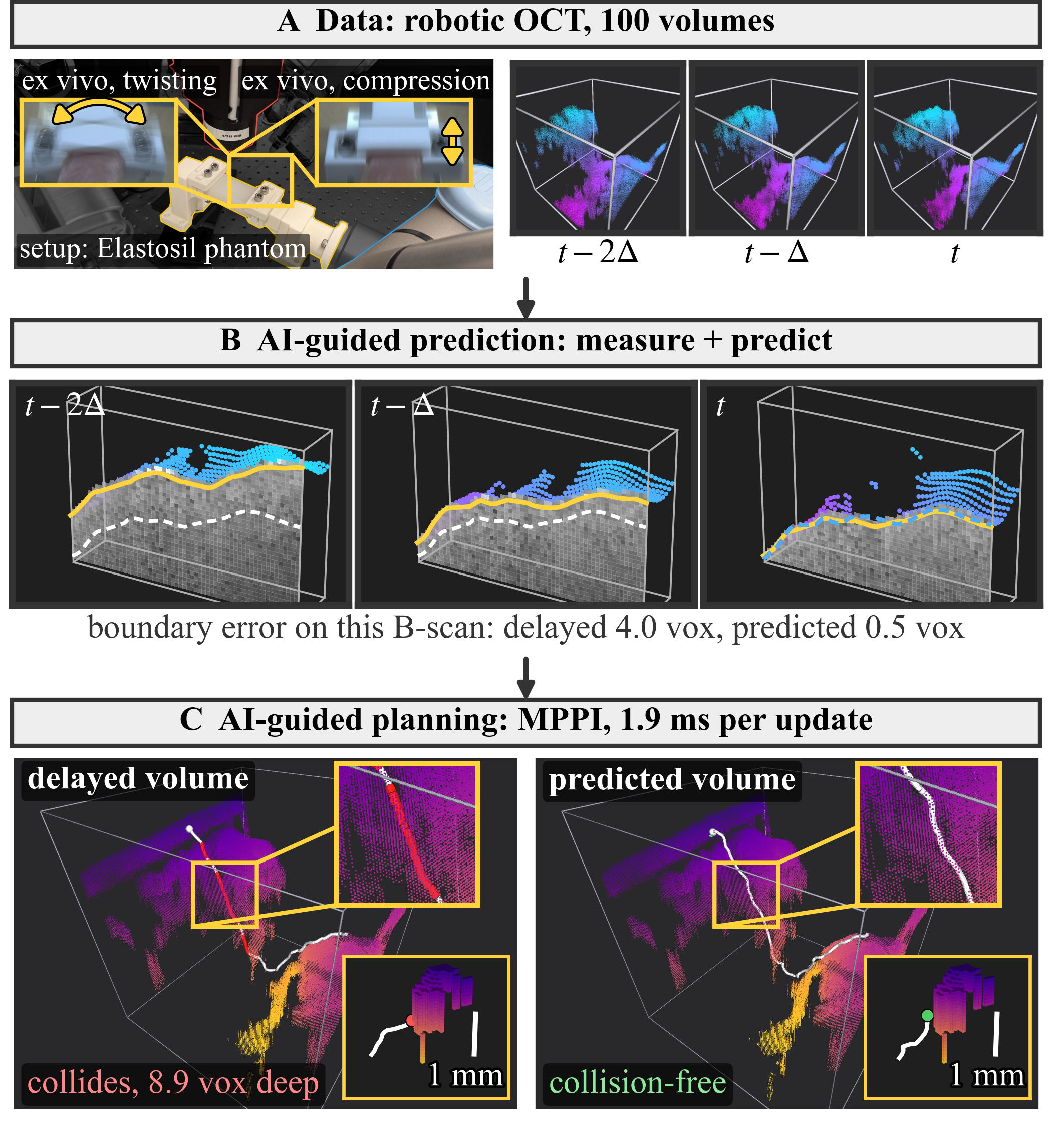}
\caption{%
Volumetric prediction and motion planning in 4D OCT under intrinsic tissue deformation.
\textbf{(A)~Data collection:} A UR5e robot deforms the specimen with a periodic, respiration-inspired motion while OCT acquires a volume sequence.
Camera images show the Elastosil phantom setup and the \emph{ex vivo} twisting and compression.
Each volume shows the superficial tissue layer, colored by depth.
\textbf{(B)~Prediction:} Registration measures the motion between past volumes, and constant-velocity extrapolation with a small learned correction predicts how this motion continues.
Each block is cut at one B-scan, with the tissue surface behind the slice colored by depth.
Each slice compares the boundary at its own time (yellow) with the boundary at $t$ (white, dashed); at $t$, the predicted boundary (blue, dashed) lies on the true one.
\textbf{(C)~Planning:} With model predictive path integral (MPPI) control, planning on the delayed volume drives the tool into the tissue, whereas planning on the predicted volume makes the same trial collision-free.
Top, magnified region; bottom, 3D local view of the true tissue layer at the deepest point ($1$\,mm depth bar).
}
\label{fig:modules}
\end{figure}

\IEEEPARstart{V}{olumetric} soft-tissue deformation is a core problem in medical robotics research where tissue usually changes its shape during surgery and interventions.
In some cases, the tissue deforms intrinsically, driven by the body's own motion.
For example, respiration displaces abdominal organs by millimeters to over a centimeter, and cardiac pulsation, peristalsis, and vascular motion add further cyclic components~\cite{keall2006aapm}.
Much of this deformation happens inside the tissue, below the surface. 
In these cases, a tissue layer can be pressed thinner, a target can move closer to or farther from a nearby structure, or a boundary between two layers can move differently from the surface above it.
We refer to this as \emph{intrinsic deformation}, the non-rigid deformation of the tissue itself, in which the interior moves differently from the surface.

For a robot that needs to keep a fixed distance from tissue, or bring a medical tool to a surface or subsurface target and hold it there, this deformation makes online motion planning challenging, since its goals and obstacles move and deform unpredictably while the robot plans and acts, whether or not it touches the tissue~\cite{taylor2016medicalrobotics}.
As the robot can only compensate for what its sensor shows, and much of the motion lies beneath the surface,  volumetric perception of the tissue becomes important in capturing this micrometer-scale deformation.

Based on this challenge, optical coherence tomography (OCT) provides the required subsurface perception, capturing the structure beneath the surface at the micrometer scale on which the robot operates~\cite{huang1991oct,drexler2015oct}.
Four-dimensional (4D) OCT, a time series of OCT volumes, shows how tissue deforms over time, but one volume raster takes about half a second to a second, so the robot acts on tissue as it was when the volume was acquired.
This delay becomes especially important for autonomous robots in medical interventions, which act without a surgeon correcting each motion.
Although supervised autonomous systems already perform soft-tissue tasks such as intestinal anastomosis, their accuracy is limited by how well they track tissue that keeps moving~\cite{leonard2014star,shademan2016supervised,saeidi2022autonomous,yang2017autonomy}.
This motivates the development of a fast volumetric tissue predictor of the next \emph{volume} so a motion planner can act, in real time, on where the tissue will be.

A natural approach is to predict the next volume directly with a spatiotemporal network that takes past volumes as input, based on an end-to-end configuration~\cite{shi2015convlstm,wang2022predrnn,bengs2020forecasting}.
In 4D OCT, however, speckle changes from volume to volume~\cite{schmitt1999speckle}, so future intensities are largely unpredictable, and a network trained on intensity error can lower this error by smoothing the newest volume rather than moving the tissue.
In our experiments, such networks brought the boundary significantly closer in only $6$ of $24$ cases on the four \emph{ex vivo} recordings (Section~\ref{sec:accuracy}).
Thus, we propose a novel strategy to separate measuring the motion from predicting it.
The deformation that has already occurred is measured by registering past volumes.
A small neural network then corrects the constant-velocity extrapolation of this motion to predict how it continues, and the newest volume is warped to the future.
The predicted volume then guides a motion planner (Fig.~\ref{fig:modules}).

We thus address a core question: 
\textit{
Can intrinsic volumetric deformation in 4D OCT be predicted by an AI-guided volumetric model, from data collected on the tissue itself, fast enough for online robot motion planning?
}
The proposed framework is intended for online use during a procedure and relies on the assumption that the tissue deforms in a repeating pattern.
Under this assumption, the prediction model can be trained once on the volumes acquired during the first few loading cycles and then run in a single pipeline with the motion planner for the remainder of the procedure.
The contributions are:
\begin{enumerate}
\item 
\textbf{Learning-based volumetric prediction framework for intrinsic tissue deformation in 4D OCT.}
\begin{itemize}
    \item Tissue-restricted deformable registration measures the past motion, and a learned correction to its constant-velocity extrapolation predicts how the motion continues, in real time. 
    \item This framework predicts a volume in $3.2$\,ms and places the tissue boundary $3.4$--$5.2\times$ closer to the truth than the delayed volume on \emph{ex vivo} tissue.
\end{itemize}
\item 
\textbf{Motion planning on learned volumetric predictions in deforming tissue.}
\begin{itemize}
\item On the trained model's predicted volume, a GPU sampling-based planner, model predictive path integral (MPPI) control, evaluates tool motions toward goals and obstacles beneath the tissue surface.
\item In simulation on the recorded data, planning on the real-time prediction raises task success from $50$ to $90\,\%$, compared with $95\,\%$ on the true tissue.
\end{itemize}
\end{enumerate}

\section{Related Work}
\label{sec:related}
\subsection{OCT-guided robotics and motion prediction in 4D OCT}
Optical coherence tomography (OCT) resolves tissue microstructure by low-coherence interferometry~\cite{huang1991oct,fujimoto2016development}.
Intraoperative and 4D systems brought it into the surgical field~\cite{carrascozevallos2016live,ehlers2014value}, and robotic platforms use it to guide needle insertion, suturing and scanning~\cite{draelos2020dalk,zhang2020microsuturing,keller2018corneal,draelos2021contactless}.
These tasks depend on OCT volumes (not only on the surface), while many systems treat the newest volume as the current state of the tissue.
For example, in OCT-guided subretinal injection, deformation-aware control reconstructs the current retina from B-scans in real time and adapts the insertion depth~\cite{arikan2025deformation}, and an LSTM predicts the motion of the inner retinal surface so that the needle moves with it~\cite{wu2025subretinal}.
Both act on the current state or on one surface, not on a predicted volume.
These methods are mainly built for retinal injection and follow the layers that set the needle depth, while neither predicts how the whole tissue volume will move before the next volume is acquired.

The closest prior work, by Bengs \emph{et al.}~\cite{bengs2020forecasting}, used end-to-end 3D and 4D networks to predict the displacement vector of a region of interest one and two steps ahead in 4D OCT of \emph{ex vivo} chicken tissue, where the motion was a rigid shift of the field of view.
Our proposed work addresses a different problem. In non-rigid deformation the interior moves differently from the surface, and a single vector per region cannot describe the motion.
We therefore measure the motion explicitly, predict the full volume, and plan robot motion on the prediction.

\begin{figure*}[!t]
\centering
\includegraphics[width=\textwidth]{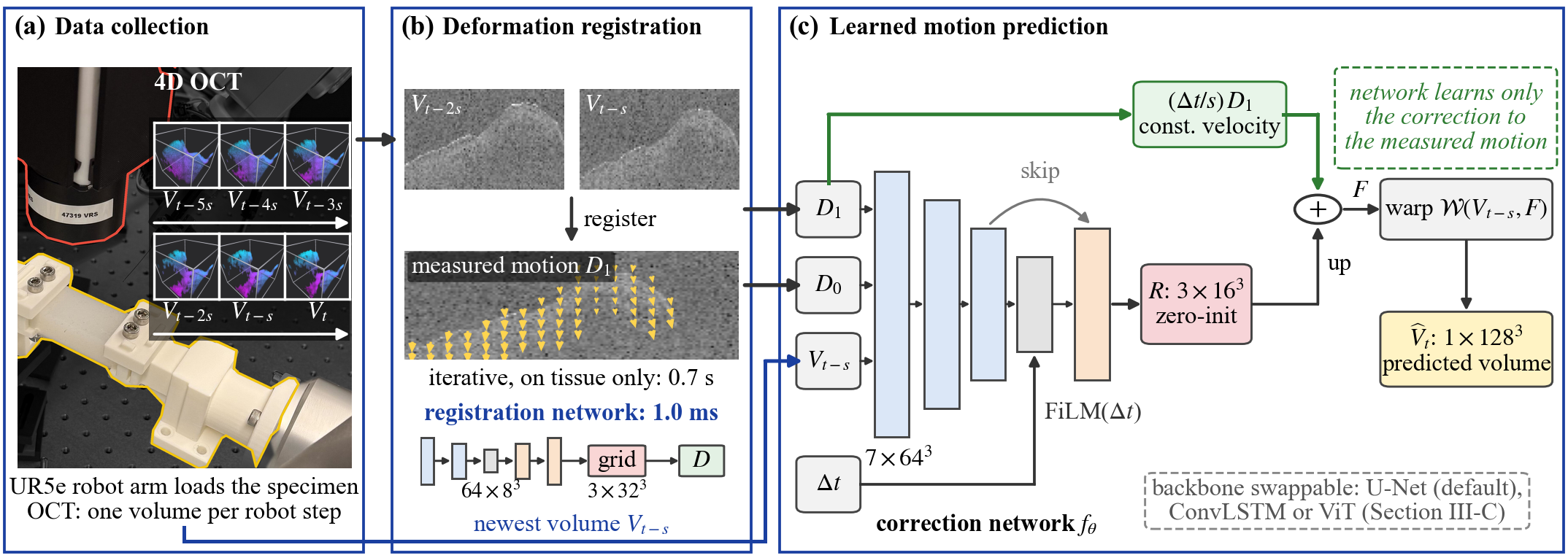}
\caption{%
Integrated framework for 4D tissue deformation prediction.  
\textbf{(a)~Data collection:} the robot arm deforms the specimen  while the OCT records a time
series of volumes (4D OCT, small volume renderings).
\textbf{(b)~Deformation registration:} the motion between two past volumes is measured as a dense displacement field
(arrows on one B-scan), by iterative optimization restricted to the tissue or, in real time, by a learned
registration network trained against it.
The panel shows $D_1$, registered from $V_{t-2s}$ to $V_{t-s}$, and $D_0$ is registered in the same way from $V_{t-3s}$ to $V_{t-2s}$.
\textbf{(c)~Learned motion prediction:} the newest volume and the two measured fields enter a 3D U-Net (or
ConvLSTM or ViT, \appref{app:architectures}) conditioned on the horizon $\Delta t$. 
Its zero-initialized output
$R$ is a correction added to the constant-velocity extrapolation of the latest motion, and the newest volume is
warped by the sum into the predicted volume.
}
\label{fig:method}
\end{figure*}

\subsection{Tissue motion prediction from 2D surfaces to volumes}
In medical robotics and biomedical research, tissue motion has been estimated and predicted at three levels of dimensionality.
In two dimensions, camera and stereo methods track the visible surface during minimally invasive surgery~\cite{stoyanov2005softtissue}.
In three dimensions, physiological motion compensation predicts cyclic respiratory and cardiac motion of a target point by filtering~\cite{ginhoux2005active,riviere2006compensation} or model-based estimation~\cite{ortmaier2005motion,bebek2007beating}, a low-dimensional trajectory rather than a dense field.
Motion beneath the surface needs a dense volumetric field rather than a trajectory.
Volumetric motion between two volumes is measured by deformable registration, from free-form deformations~\cite{rueckert1999ffd}, demons~\cite{thirion1998demons} and diffeomorphic formulations~\cite{avants2008syn} to learned registration~\cite{balakrishnan2019voxelmorph,dalca2019diffeomorphic}.
In MRI-guided radiotherapy, transformer~\cite{romaguera2023conditional} and diffusion~\cite{thibeault2024diffusion} models predict 4D organ deformation from 2D cine surrogates for beam control, at organ scale.
In CT, continuous-time 4D reconstruction recovers respiratory motion from X-ray projections~\cite{yu2025x2gaussian}, but it reconstructs measured volumes and does not predict future ones.
In computer vision, future frames are predicted by recurrent convolutional and video-prediction networks~\cite{shi2015convlstm,wang2022predrnn,finn2016unsupervised} on 3D U-Net~\cite{cicek20163dunet} or transformer~\cite{dosovitskiy2021vit} backbones.
When applied to OCT, these networks predict appearance rather than motion.
However, these lines of work leave a gap for OCT-guided robots.
For example, the surface and point predictors miss the interior, registration measures only past motion, MRI forecasting infers 3D motion from 2D slices at organ scale, and video prediction of OCT intensities is dominated by speckle.
Uniquely in our work, we combine registration and learning at the micrometer scale of OCT, where registration restricted to the tissue measures the past volumetric motion from full volumes and the network predicts only how that measured motion continues.

\subsection{Planning under deformation and sensing delay}
In medical robotics, motion planning around moving tissue needs to compensate for the sensing delay.
A classic way to compensate for delay is to predict the current state of the controlled system and act on that prediction, as in the Smith predictor~\cite{smith1959controller}.
We apply the same principle to the tissue volume.
Planning around soft tissue usually relies on physical models~\cite{delingette1998softtissue,cotin1999realtime} whose material parameters are usually unknown during an intervention, and deformation-aware planning from cameras sees only the surface.
By contrast, sampling-based model predictive control~\cite{williams2016mppi,williams2018information} needs no material model and accepts any cost evaluated on sampled trajectories.
GPU implementations can evaluate many sampled trajectories in parallel and reach control rates suitable for reactive manipulation~\cite{bhardwaj2022storm,pezzato2025sampling}, and recent work applies sampling-based control in surgical robotics, for tip tracking of an intraocular snake robot~\cite{esfandiari2025mppi} and for planning volumetric laser ablation~\cite{wang2025ablation}.
These controllers plan on the current robot state or on a static preoperative tissue model, not on a prediction of the deforming tissue.
In our work, we develop a strategy to plan with MPPI instead in a predicted 3D \emph{environment}, the predicted tissue volume, for medical tasks at and beneath the tissue surface, to compensate for the sensing delay with real-time update capabilities.

\section{Volumetric Deformation Prediction in 4D OCT}
\label{sec:method}
In this work, predicting intrinsic deformation is formulated as a self-supervised problem for online use. The later volumes of the same recording serve as labels, so a model can be trained without manual annotation on data collected from the tissue itself during the procedure.
The design follows from two observations. OCT intensities cannot be extrapolated because speckle changes between volumes, but the tissue motion can, so the framework measures the motion by registration and predicts the motion, not the image. 
Over a short horizon most of that motion continues at constant velocity, so the network learns only the correction to this prior, and the newest measured volume is warped instead of generating a new one.

Thus, after the problem formulation and evaluation metrics (Section~\ref{sec:formulation}), we develop the framework in three steps (Fig.~\ref{fig:method}). The tissue region is extracted from each volume, its motion between past volumes is measured by deformable registration, and a neural network predicts how the measured motion continues.
The predicted volume is passed to the planner of Section~\ref{sec:planning-method}.
The steps are separated for the following reason.
An alternative is to learn the prediction end to end~\cite{shi2015convlstm,wang2022predrnn,bengs2020forecasting}, with a spatiotemporal network that takes the raw past volumes and outputs the future volume, or a field that warps the newest one, trained on intensity error.
Such a model needs no registration step, but its only training signal is the intensity.

In our experiments, these networks lower the intensity error mainly by smoothing the newest volume rather than by moving the tissue, and their boundary is rarely significantly closer than that of the delayed volume (Section~\ref{sec:accuracy}).
The main cause is likely OCT speckle, which changes from volume to volume~\cite{schmitt1999speckle} and makes future intensities unpredictable.
Therefore, we  propose a framework to separate the steps, where the motion measured by registration is smooth and physically plausible, and warping the newest volume keeps the measured texture and a sharp boundary.

\subsection{Problem formulation and evaluation metrics}
\label{sec:formulation}
Let $V_t \in [0,1]^{N^3}$ be the OCT volume at time $t$ on an $N^3$ voxel grid and $\Delta$ the delay. 
A planner acting at time $t$ has access to $V_{t-\Delta}$ and earlier volumes, not to $V_t$.
We seek an estimate $\Vhat_t$ from three past volumes, $V_{t-3s}$, $V_{t-2s}$ and the newest volume $V_{t-s}$, spaced by the history interval $s$.
Thus, three volumes give two measured motion fields, and the latest one sets the constant-velocity prior while the earlier one shows the network how the motion changes.
The prediction horizon $\Delta t$ is the time from the newest volume to $t$, so it equals the delay $\Delta$.
To test the prediction both under controlled conditions and under conditions closer to deployment, two acquisition modes are used.

In a stop-and-scan controlled study, the history interval and the delay are equal at test, $s = \Delta = 2$\,s (nominal).
The robot holds its pose during each raster, so each volume is a static snapshot of one deformation state, free of motion during the scan.
A volume is recorded per robot step, the nominal time unit of $1$\,s, and we evaluate $\Delta = 2$\,s (two volumes).
This controlled mode tests the algorithm under ideal conditions, as it isolates the delay and provides a clean reference volume for every prediction.

In continuous mode, which mimics the realistic scenario, the history intervals and the horizon vary independently.
The OCT scans continuously while the tissue deforms under the same periodic loading. One volume is one raster of about $0.471$\,s, and history and prediction times are irregular.
This mode removes the idealization of stop-and-scan and is closer to acquisition during a procedure.
The same formulation handles both modes, because history intervals and horizon are inputs.

For both modes, we define two evaluation criteria, one for the prediction and one for the online motion planning. 
\subsubsection{Volumetric tissue prediction criteria} 
For a volume $V$, let $\mathcal{S}(V)(x,y)$ be the depth of the superficial tissue boundary in lateral voxel column $(x,y)$ (Section~\ref{sec:layer}).
We report the boundary error as a mean absolute error (MAE),
\begin{equation}
\mathrm{MAE} = \frac{1}{|\Omega|}\sum_{(x,y) \in \Omega}
\bigl| \mathcal{S}(\Vhat_t)(x,y) - \mathcal{S}(V_t)(x,y) \bigr| ,
\label{eq:surface-mae}
\end{equation}
over the set $\Omega$ of columns in which both volumes contain tissue.
Because the boundary covers only the surface, we also report the 3D motion error, a prediction error over the whole tissue region. It is the mean distance, in mm, between the predicted displacement and the displacement registered from $V_{t-s}$ to the true $V_t$.
Its reference is itself a registration, so it complements the boundary error, which is measured on the volumes directly (\appref{app:metrics}).

\subsubsection{Motion planning criteria} 
Given the pre-trained volumetric prediction model, we test our motion planning framework in simulation. 
The tissue boundary is the obstacle the planner avoids.
The accuracy inside the tissue, beneath this boundary, is tested by the subsurface planning task (Table~\ref{tab:planning}).
Each belief (the tissue estimate the planner acts on, Section~\ref{sec:planning-method}) is scored by its success rate over $20$ seeds per condition and, pooled over all conditions, its collision rate.
We report these statistics in Section~\ref{sec:planning}. 

\subsection{Tissue-region extraction and deformation registration}
\label{sec:layer}
\label{sec:registration}
\subsubsection{Tissue region of each OCT volume} 
As no labeled tissue layers exist for these specimens,  tissue is separated from background without supervision. Each volume is smoothed and thresholded at $k$ robust standard deviations above its own background level,
\begin{equation}
\tau(V) = \operatorname{med}(\tilde V) + k \cdot 1.4826 \cdot \operatorname{med}\bigl(|\tilde V -
\operatorname{med}(\tilde V)|\bigr), \quad k = 5,
\label{eq:threshold}
\end{equation}
where $\operatorname{med}(\cdot)$ is the median over the voxels of the smoothed volume $\tilde V$ below its top rows, which hold a bright acquisition artifact.
Since most voxels are background, the median and the median absolute deviation describe the background and are hardly affected by the bright tissue, and the constant factor $1.4826$, fixed by the Gaussian distribution, scales the median absolute deviation to a standard deviation~\cite{rousseeuw1993}.
The threshold $k = 5$ is selected empirically, as the largest value that detects at least half of the lateral field on average over seven frames sampled evenly from frames $0$--$79$ of each stop-and-scan recording (the frames used for training and model selection, not the test frames), and lowering it does not weaken the reported gains (\appref{app:layer}).
After thresholding, isolated bright voxels (speckle) are removed, and the first remaining voxel in each column gives the boundary $\mathcal{S}$.
The tissue region extends $12$ voxels (about $1$\,mm) below the boundary (\appref{app:layer}).
The low-contrast phantoms and one continuous recording use a lower $k$ (\appref{app:phantoms}).

\subsubsection{Iterative deformation registration} 
The registration module is needed since the motion, not the intensity, can be extrapolated.
The OCT intensities do not show motion directly, as speckle changes between volumes even where the tissue does not move.
Thus, registration turns two volumes into an explicit displacement field, which supplies the constant-velocity term, the warp and the motion inputs of the network.
It finds the field that maps one volume onto another (\appref{app:registration}), which is estimated coarse to fine on a control grid (resolutions $32$, $64$, $128$ with control grids $8$, $16$, $32$), smoothing by design.

To reduce the influence of background speckle, the similarity (local normalized cross-correlation) is computed only in the tissue region of the fixed volume, dilated by four voxels. On chicken compression, tissue covers $41$--$71\,\%$ of the lateral field and forms a thin band in depth, so a similarity over the whole volume would be dominated by speckle.
The registration still takes the whole volumes as input, and the tissue region only restricts where the similarity is computed.
A field measured at $128^3$ applies to finer grids (\appref{sec:backbones}).
\subsubsection{Learned registration for real-time operation} 
As iterative registration takes about $0.7$\,s per volume pair, longer than one $0.471$\,s raster,  it is typically too slow for continuous acquisition.
We therefore replace it at run time by a registration network, a small 3D U-Net ($0.58$\,M parameters) that maps the fixed and moving volumes to a field on the same $32^3$ control grid in one forward pass, in $1.0$\,ms.
It is trained once per specimen, without manual labels and on frames $0$--$79$ only (\appref{app:training}).
Its loss is the same tissue-restricted similarity, plus smoothness and, where available, the distance to the iterative registration field (weight $0.2$), computed on volume pairs $1$--$6$ frames apart.
The iterative registration thus remains the reference and  the training target of the learned one.

\subsection{Learned spatiotemporal motion prediction}
\label{sec:forecast}
The proposed registration module measures how the tissue has moved, but not how the motion will continue.
Under periodic loading the motion reverses direction twice in each cycle, so extrapolating the latest motion at constant velocity overshoots at every turning point.
Therefore, a separate neural network learns a correction to that extrapolation, from the newest volume and the measured motion.
The prediction is spatiotemporal, as the network receives the newest volume, the two measured fields and the requested horizon.

Specifically, let $D_1$ be the registered displacement from $V_{t-2s}$ to $V_{t-s}$ and $D_0$ that from $V_{t-3s}$ to $V_{t-2s}$, where $s$ is the history interval.
The predicted displacement is
\begin{equation}
\begin{aligned}
F &= \underbrace{\frac{\Delta t}{s}\, D_1}_{\text{constant velocity}} \;+\; \underbrace{\mathcal{U}\bigl(R\bigr)\vphantom{\frac{\Delta t}{s}}}_{\text{learned correction}},\\
R &= f_\theta\bigl(V_{t-s},\, D_1,\, D_0,\, \Delta t\bigr),
\end{aligned}
\label{eq:forecast}
\end{equation}
where $F$ is the predicted displacement field, which moves each voxel of the newest volume $V_{t-s}$ to its expected position at time $t$.
The first term extrapolates the latest measured motion at constant velocity over the horizon $\Delta t$, and the second corrects that extrapolation where the motion speeds up, slows or reverses.
Here, ``constant velocity'' is a short-term prior, not a constraint.
The latest measured motion is re-estimated with every new volume and extrapolated only over the horizon, and the correction adjusts it near the turning points (in stop-and-scan, the correction's gain comes from the newest volume, not from the motion inputs, \appref{sec:backbones}).

\subsubsection{Network input and output} 
The input of the correction network $f_\theta$ is a seven-channel $64^3$ tensor. 
It stacks the newest OCT volume (one channel) and the two motion fields registered between the three past volumes (three components each), all downsampled from $128^3$.
The network's output $R$ is a three-component correction (two lateral, one axial) on a coarse $16^3$ grid, which $\mathcal{U}$ upsamples  trilinearly to the $128^3$ volume.
A coarse grid is sufficient because tissue motion is smooth over several voxels.
It also keeps the network small, fast and less prone to fitting speckle.
The estimate is the newest volume warped by $F$, $\Vhat_t = \mathcal{W}(V_{t-s}, F)$~\cite{jaderberg2015stn}, so the prediction is a full volume whose tissue is moved, not re-synthesized.
The output layer is zero-initialized, so the untrained model \emph{is} the constant-velocity prediction, and training adds only the correction to that extrapolation.
The horizon enters the extrapolation and, through feature-wise linear modulation (FiLM)~\cite{perez2018film}, the network itself. A small embedding of $\Delta t$ scales and shifts the bottleneck features, so one network predicts every horizon in its training range.
In the continuous mode, the motion inputs are divided by their own intervals. 
Thus, the network accepts irregular history intervals and horizons.

\subsubsection{Correction network}
The correction network $f_\theta$ is a 3D U-Net~\cite{cicek20163dunet} ($0.79$\,M parameters), which is the smallest and fastest of the three backbones.
To test whether a stronger temporal or global model would help, we also use a convolutional LSTM~\cite{shi2015convlstm}, which reads the history as a two-step sequence and so also sees $V_{t-2s}$, and a 3D vision transformer~\cite{dosovitskiy2021vit} ($2.82$\,M parameters), whose horizon enters as a time token.

All three share the inputs, the correction head and the output path (\appref{app:architectures}).
Neither alternative improves accuracy, as all three place the boundary within $0.07$ voxels of one another and $2.8$--$5.0\times$ closer than the delayed volume (\appref{sec:backbones}).
Once the motion is measured, the history is two motion fields and the correction is smooth, so the gain comes from the formulation, not the architecture.
\par 
Every backbone is trained once per specimen, without manual labels, with the same loss and schedule,
\newcommand{\lterm}[1]{#1\vphantom{\mathcal{L}_{\mathrm{epe}}}}
\begin{equation}
\begin{aligned}
\mathcal{L} = {}& \lambda_f \underbrace{\lterm{\mathcal{L}_{\mathrm{epe}}}}_{\text{motion agreement}}
+ \lambda_n \underbrace{\lterm{\mathcal{L}_{\mathrm{ncc}}}}_{\text{image agreement}}\\
&+ \lambda_d \underbrace{\lterm{\mathcal{L}_{\mathrm{dice}}}}_{\text{shape agreement}}
+ \lambda_s \underbrace{\lterm{\mathcal{L}_{\mathrm{smooth}}}}_{\text{smoothness of } R},
\end{aligned}
\label{eq:loss}
\end{equation}
with $\mathcal{L}_{\mathrm{epe}}$ the endpoint error of $F$ to the motion registered from $V_{t-s}$ to $V_t$, $\mathcal{L}_{\mathrm{ncc}}$ the local normalized cross-correlation of $\Vhat_t$ and $V_t$ (image agreement), $\mathcal{L}_{\mathrm{dice}}$ the soft Dice overlap of their tissue regions (shape agreement, differentiable) and $\mathcal{L}_{\mathrm{smooth}}$ the smoothness of $R$, the first three on the tissue region, without manual labels (\appref{app:training}).
The weights $\lambda_f = \lambda_n = 1$, $\lambda_d = 0.5$ and $\lambda_s = 0.1$ are set empirically and kept the same for every recording.
In an ablation study, removing the motion term ($\lambda_f = 0$) changes the boundary error by at most $0.06$ voxels (Table~\ref{tab:ablations}).
One objective function serves all three backbones, as it uses only their common output ($F$, $\Vhat_t$).

\section{Motion Planning on Predicted Volumes}
\label{sec:planning-method}
During the tissue deformation, a pre-trained volumetric prediction framework can compensate for the sensing delay when the robot's controller acts on its prediction.
Here, the controller plans volumetrically, checking every candidate tool motion against the predicted tissue boundary and, for targets inside the tissue, against the material points within it.
A planner acting on the delayed volume avoids the tissue where it was, so when the tissue has since moved toward the tool, the planner keeps its distance from empty space and collides with tissue it has not yet seen.

The predicted volume replaces the delayed one as the planner's \emph{belief}, its estimate of the current tissue, so the robot acts on where the tissue is predicted to be.
The belief is the only element that differs between the compared conditions.
To plan on it, the prediction is segmented as in Section~\ref{sec:layer}, and its boundary becomes a height-field obstacle.
A model predictive path integral (MPPI) controller~\cite{williams2016mppi} then samples short tool trajectories on the GPU, scores each against the obstacle and the task, and executes the cost-weighted average of the sampled motions.
Collisions are counted against the \emph{true} current tissue, not against the belief, so a planner that trusts a wrong prediction will be penalized (\appref{app:planning}).

We define three planning tasks for common OCT-guided procedures on deforming tissue (simulation studies): 
\begin{itemize}
\item \emph{Approach-and-hold} (fixed standoff): the tool moves from the side to $6$ voxels (about $0.5$\,mm) above one tissue column and keeps that distance while the tissue deforms. This mimics holding a laser fiber or a needle tip at its working distance above tissue that moves with breathing, for example before a treatment or an insertion at one site.
\item \emph{Standoff-scan} (lateral scan): the tool moves sideways along a line at the same standoff, so it follows the surface both as it moves and as its height changes along the path. This mimics sweeping an imaging probe or a treatment laser across moving tissue at a constant distance, as in robotic OCT imaging of a larger area~\cite{draelos2021contactless}.
\item \emph{Subsurface} (target beside an obstacle): the tool reaches and holds a target $6$ voxels below the surface without touching an obstacle of radius $2.5$ voxels nearby. This mimics placing a needle tip at a target inside the tissue next to a vessel or another structure that must not be touched, as in subretinal injection or needle insertion beside critical structures~\cite{wu2025subretinal,arikan2025deformation}. Points inside the tissue carry no visible marker, so the positions of the target and the obstacle are carried from frame to frame by the registered motion (chained registration, \appref{app:subsurface}).
\end{itemize} 
Planning on the delayed volume and on the true tissue (ground truth, the best achievable belief) gives the lower and upper references of
every task.
Between them, a surface-only belief moves the boundary and the points beneath it by a Kalman prediction of its height, while constant velocity and the proposed prediction move the volume.
Comparing these beliefs tests whether prediction helps at all, whether predicting the volume helps beyond the surface, and whether the learned correction helps beyond constant velocity.

\section{Physical Experiments on a Robotic OCT Setup}
\vspace{+2mm}
\label{sec:experiments}
\subsection{Robotic OCT data collection}
\label{sec:system}
\begin{figure}[!t]
\centering
\includegraphics[width=\columnwidth]{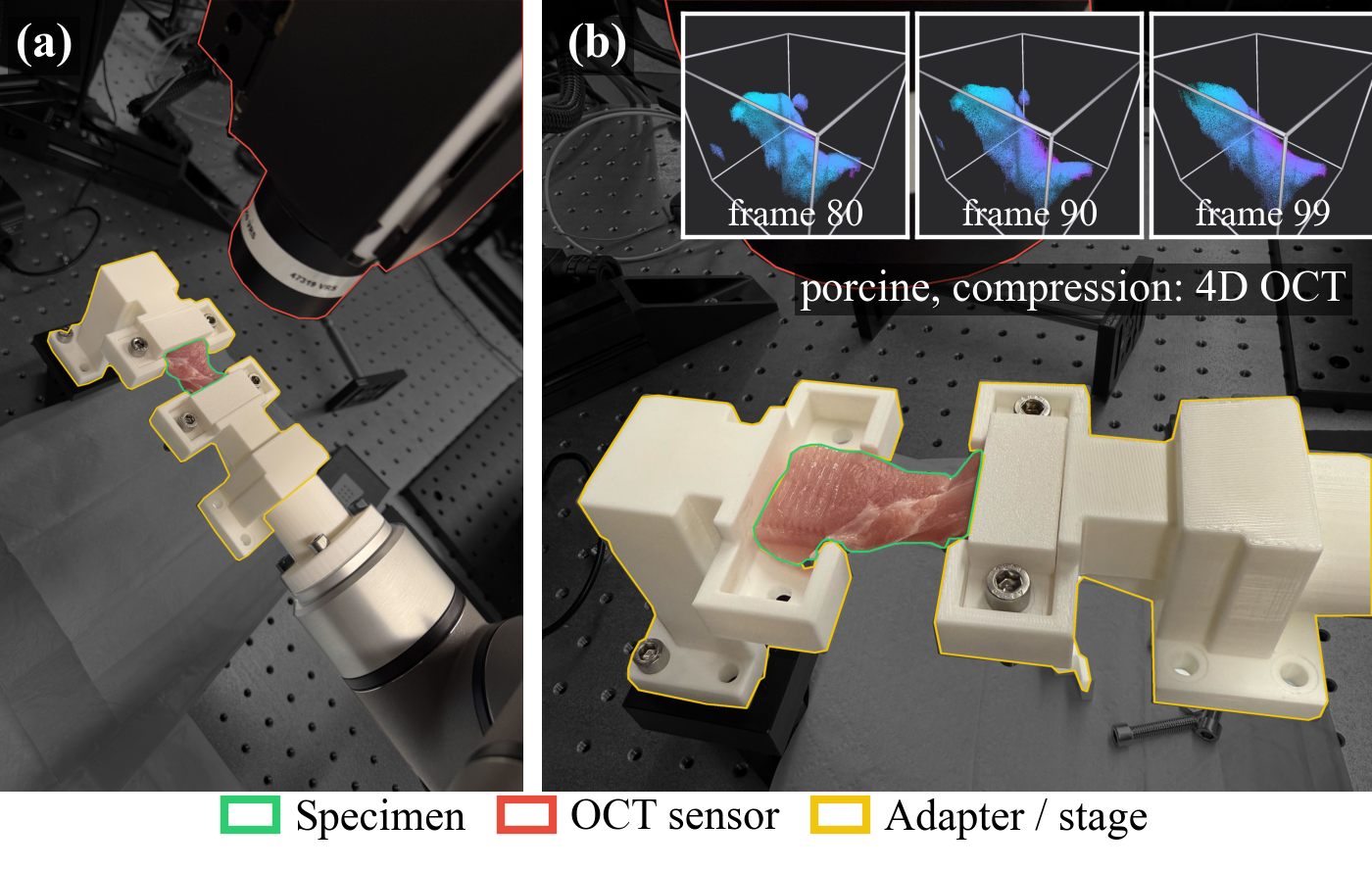}
\caption{
Robotic OCT setup.
(a)~Tissue specimen under the OCT sensor, attached between a fixture on the table and a fixture moved by the UR5e.
(b)~Close-up of an \emph{ex vivo} specimen, with three OCT volumes of a porcine specimen under compression over the unseen test half period (4D OCT).
Specimen (green), OCT sensor (red) and adapter (yellow) are outlined (Segment Anything~\cite{kirillov2023segment}).
The rest of each image is darkened to highlight these parts.
}
\label{fig:setup}
\end{figure}

For data collection, a swept-source OCT engine served as the volumetric sensor.
A collaborative manipulator (UR5e, Universal Robots) was used to generate repeatable, programmable, periodic loading (Fig.~\ref{fig:setup}).
All methods were compared on the same recorded deformation.

\subsubsection{OCT sensor}
Specifically, a $1064$\,nm swept-source engine with a Mach--Zehnder fiber interferometer, a balanced photoreceiver (Thorlabs) and an ATS-9364 digitizer (AlazarTech) acquire A-scans that a  galvanometer scanner assembles into volumes.

For stop-and-scan acquisition, the OCT volumes are $512\times512\times768$ samples.
In continuous mode, a volume is $256\times256\times1486$ samples and takes about $0.471$\,s to acquire ($400$\,kHz A-scan rate).
All volumes are resampled to $128^3$ for  the experiments.
With the calibrated pixel pitch of $0.06972\times0.06972\times0.01337$\,mm (lateral axes treated as equal because they differ by $<5\,\%$), the field of view is approximately $35.7\times35.7\times10.27$\,mm.
At $128^3$ one voxel is $0.281$\,mm laterally and $0.081$\,mm axially (boundary errors are axial).

\subsubsection{Robot and deformation stage}
The robot arm is attached to a 3D-printed (PLA) dual-interface adapter that holds the specimen between a fixture anchored to the table and a fixture moved by the robot.
Two respiration-inspired periodic loading patterns are commanded. In \emph{compression} the moving fixture travels along the specimen's long axis, and in \emph{twisting} it rotates about the same axis.

In stop-and-scan, the \emph{ex vivo} specimens are compressed by about $10$\,mm or twisted by about $30^\circ$, and the phantoms by about $9$ and $5$\,mm or $10^\circ$ and $20^\circ$.

In continuous mode, chicken and porcine tissue are compressed by about $5$ and $10$\,mm and both twisted by about $40^\circ$.
The settings differ because soft tissue does not reliably follow the commanded pattern, so each was adjusted until the specimen showed the intended deformation.
One loading cycle lasts  about $10$--$17$\,s in continuous mode.

\subsubsection{Ex vivo specimens and phantoms}
\begin{figure*}[!t]
\centering
\includegraphics[width=\textwidth]{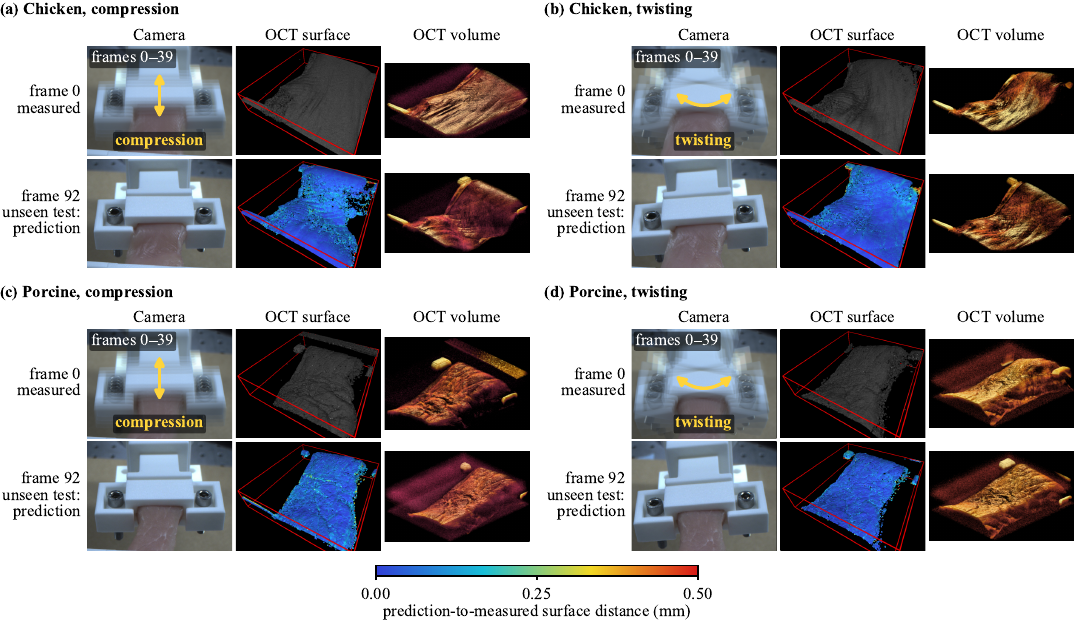}
\caption{
\emph{Ex vivo} specimens, loading and predicted surfaces.
(a)--(d)~Camera image, OCT tissue surface and OCT volume rendering of each recording at frame~$0$ (measured) and at unseen test frame~$92$, where the surface is the prediction colored by its distance to the measured surface ($0$--$0.5$\,mm).
The top camera image blends one full loading cycle (frames given in the image) with graded transparency (later frames stronger), so the overlaid frames show the motion.
The yellow arrow marks the loading (vertical for compression, rotation about the specimen's long axis for twisting). 
}
\label{fig:studies-exvivo}
\end{figure*}

Specimens are \emph{ex vivo} chicken and porcine tissue and phantoms of Silicone 40A and Elastosil P7600 with an embedded structure, each recorded in one session without remounting (Fig.~\ref{fig:studies-exvivo}).

\subsection{Data split, protocol and statistical evaluation}
\label{sec:statistics}
The evaluation focuses on four \emph{ex vivo} stop-and-scan recordings (chicken and porcine, each under compression and twisting), $100$ volumes each, resampled to $128^3$.
Each recording covers $2.5$ periods of the same loading pattern ($40$ volumes per period).
The first two periods (frames $0$--$79$) are used for training (odd frames) and validation (even frames).
The last half period (frames $80$--$99$) is used only as the test set, never seen in training or model selection, and it gives $14$ test sequences per recording.
The split follows the intended workflow (observe the tissue for a few cycles, train once, then predict its later motion), emulated here offline on the recorded volumes.
One frame is one robot step (nominally $1$\,s), so a history interval of $s$ frames is nominally $s$ seconds.
Training uses $s \in \{2,4,6\}$ on frames $0$--$79$ so that the network learns several horizons, and testing uses $s=2$, the $2$\,s delay (Table~\ref{tab:accuracy}), with every history volume inside the unseen test frames $80$--$99$.

For continuous mode, the same four conditions were recorded again in continuous acquisition, each as three separate takes (recording runs) of about $20$\,s.
The first two takes are used for training, and the last take recorded is used only for testing.
The phantom recordings follow the same protocol (\appref{app:phantoms}).
The OCT image intensity is normalized once per recording on frames $0$--$79$ only (\appref{app:normalisation}).
We compare all methods on the same unseen test sequences, so every test is paired.
For the prediction error we use the paired Wilcoxon signed-rank test, which takes the difference between two methods on each sequence and asks whether one method is lower more consistently than chance would give, without assuming that the differences are normally distributed~\cite{wilcoxon1945individual}.
For planner success, a binary outcome (success or failure) per seed, we use McNemar's test in its exact form, which counts only the seeds on which the two beliefs disagree~\cite{mcnemar1947note}.

When the same comparison is tested several times  (e.g., once per recording or once per baseline), the $p$-values of these tests are adjusted by the Benjamini--Hochberg procedure~\cite{benjamini1995fdr}, which limits the expected share of false positives among the significant results.
A comparison tested only once is reported without adjustment, and a result is called significant when its (adjusted) $p$-value is below $0.05$.
Intervals are $95\,\%$ bootstrap intervals, obtained by resampling the test sequences.
For the accuracy tests of the proposed models, each test sequence's error is first averaged over the three training seeds, so each recording contributes one test.
\par 
To test whether the prediction runs within one raster of continuous acquisition ($0.471$\,s), we time it on one RTX~5080 GPU.
The iterative pipeline of the proposed prediction, with iterative registration, takes $717$\,ms per new volume, of which $714$\,ms is registration.
The real-time pipeline, with the learned registration, takes $3.2$\,ms including the tissue-region extraction for the planner (median over eight recordings, each timed five times, with $90\,\%$ of the runs within $3.1$--$3.5$\,ms, Table~\ref{tab:accuracy}, time of each step in \appref{app:timing}).
One MPPI update takes $1.9$\,ms. A full step of a simulated trial, which also scores the tool against the true tissue, takes at most $3.3$\,ms.

\section{Results}
\label{sec:results}
\subsection{Prediction accuracy in stop-and-scan acquisition}
\label{sec:accuracy}
\begin{table*}[t]
\centering
\caption{Prediction accuracy (boundary MAE, voxels) and computation time per new volume}
\label{tab:accuracy}
\footnotesize
\setlength{\tabcolsep}{3.5pt}
\begin{tabular}{lcccccccOOc}
\toprule
& & \multicolumn{3}{c}{End-to-end image-space} & & & & \multicolumn{2}{c}{Proposed (ours)} & \\
\cmidrule(lr){3-5}\cmidrule(lr){9-10}
Recording & Delayed & CNN-LSTM & U-Net & ViT & Surf.\ Kalman & Damped CV & CV & Iterative & Real-time & Ceiling \\
\midrule
\multicolumn{11}{l}{\textit{Ex vivo, stop-and-scan, $s = 2$\,s}} \\
Chicken, compr. & 2.94 & 2.77 & 3.40 & 2.89 & 2.16 & 0.88 & 0.95 & 0.74 $\pm$ 0.01 & \textbf{0.72} & 0.63 \\
Chicken, twist. & 2.24 & 1.72 & 2.25 & 2.28 & 0.89 & 0.50 & 0.51 & 0.53 $\pm$ 0.00 & \textbf{0.49} & 0.43 \\
Porcine, compr. & 1.44 & 1.78 & 1.83 & 1.52 & 1.17 & 0.65 & 0.69 & 0.45 $\pm$ 0.00 & \textbf{0.42} & 0.26 \\
Porcine, twist. & 2.06 & 2.10 & 6.46 & 2.09 & 0.78 & 0.43 & 0.43 & 0.41 $\pm$ 0.00 & \textbf{0.40} & 0.25 \\
\addlinespace
\multicolumn{11}{l}{\textit{Ex vivo, continuous}} \\
Chicken, compr. & 6.50 & -- & -- & -- & -- & 4.64 & 5.15 & 2.44 $\pm$ 0.08 & \textbf{2.41} & 0.52 \\
Chicken, twist. & 2.68 & -- & -- & -- & -- & 1.57 & 1.57 & 1.08 $\pm$ 0.01 & \textbf{0.90} & 0.30 \\
Porcine, compr. & 5.76 & -- & -- & -- & -- & 2.99 & 2.94 & 1.42 $\pm$ 0.03 & \textbf{1.20} & 0.25 \\
Porcine, twist. & 2.73 & -- & -- & -- & -- & 1.30 & 1.30 & 0.85 $\pm$ 0.06 & \textbf{0.73} & 0.20 \\
\addlinespace
\multicolumn{11}{l}{\textit{Silicone phantoms, stop-and-scan, $s = 2$\,s}} \\
Silicone 40A, compr. & 1.97 & 0.78 & 1.79 & 1.60 & 1.12 & 0.56 & 0.49 & 0.49 $\pm$ 0.02 & \textbf{0.45} & 0.35 \\
Silicone 40A, twist. & 1.07 & 1.30 & 0.93 & 0.92 & 0.49 & 0.36 & 0.41 & 0.38 $\pm$ 0.01 & \textbf{0.32} & 0.21 \\
Elastosil, compr. & 3.76 & \textbf{1.18} & 6.32 & 3.33 & 1.28 & 1.82 & 1.66 & 1.64 $\pm$ 0.02 & 1.34 & 0.85 \\
Elastosil, twist. & 1.28 & 1.44 & 1.63 & 1.36 & 0.68 & 0.52 & 0.52 & 0.50 $\pm$ 0.02 & \textbf{0.46} & 0.32 \\
\midrule
Time per new volume (ms) & 1.0 & 46.6 & 41.9 & 26.8 & 2.8 & 716 & 716 & 717 & 3.2 & -- \\
\bottomrule
\end{tabular}
\tablenote{Boundary MAE (mean absolute error of the tissue-boundary depth, Eq.~\eqref{eq:surface-mae}) in voxels of the $128^3$ grid ($1$ voxel $= 0.081$\,mm axially). Stop-and-scan: mean over the 14 unseen test sequences (last half loading period). Continuous: pooled over 96--104 randomly timed sequences of the unseen test take, horizons $0.47$--$1.88$\,s. Iterative: iterative registration and prediction network, mean $\pm$ standard deviation over three seeds. Real-time: learned registration and prediction network, mean over three seeds, trained only on the recording's first two loading periods (stop-and-scan) or fine-tuned and retrained on the training takes (continuous). End-to-end image-space networks take the three raw past volumes, one trained model each. Surf.\ Kalman predicts the surface height field alone. Damped CV scales the constant-velocity field by one factor fitted on training frames. --: not run in continuous mode. The phantoms use a lower region threshold, chosen by the coverage rule on frames $0$--$79$ ($k = 4$ for Silicone 40A and $2.5$ for Elastosil, against $k = 5$ on every \emph{ex vivo} recording, \appref{app:phantoms}). Time: per new volume on the critical path (RTX 5080, volumes on the GPU), median over the 14 unseen test frames, mean over the four \emph{ex vivo} recordings. Real-time is timed in a separate benchmark, time of each step in \appref{app:timing}. Lower is better. The best prediction in each row is in bold (the ceiling registers the true future volume and is excluded). Shaded: proposed method (ours).}
\end{table*}

\begin{figure*}[!t]
\centering
\includegraphics[width=\textwidth]{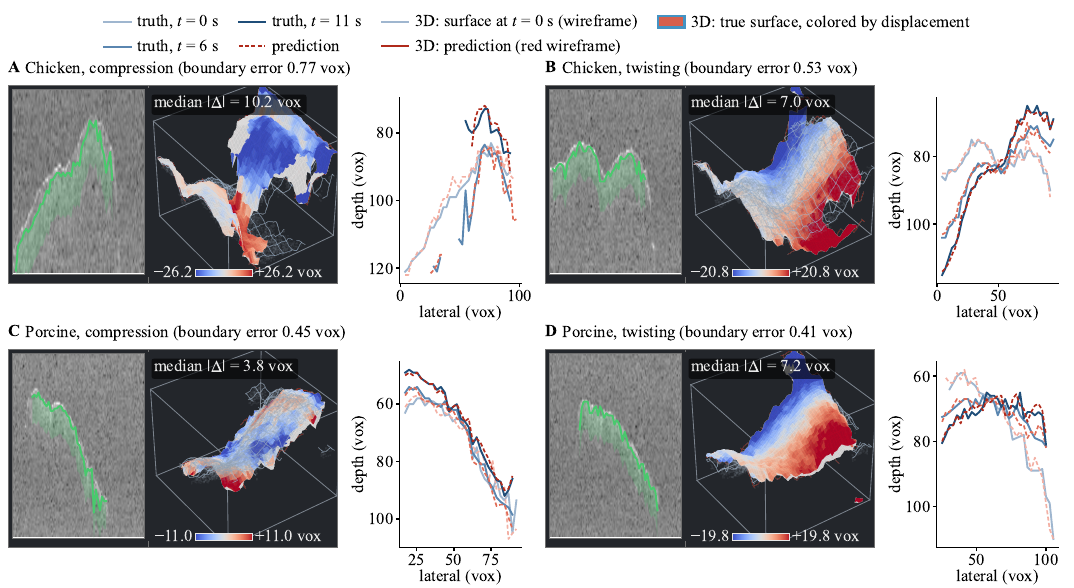}
\caption{Volumetric prediction over the unseen test period: it follows the tissue on every \emph{ex vivo} recording.
The tissue keeps moving during the test period, and the prediction follows it in 3D, which is the motion a delayed volume would miss.
(A)--(D)~Left: B-scan with the inferred boundary (green line) and the tissue region beneath it (green shading, $12$ voxels or about $1$\,mm deep).
Middle: motion over the unseen test period, shown as the true surface at the last unseen test frame, colored by how far it moved since the first frame (red away from the OCT sensor, blue toward it, white no motion), with the first frame as a pale wireframe and the prediction as a red one.
Right: surface profiles at three unseen test frames, truth solid and prediction dashed.
Each dashed prediction lies on the solid truth of its frame while the true profiles move apart (median $|\Delta|$ in the middle view).
The error in each panel title is for one seed over the frames shown, and Table~\ref{tab:accuracy} gives the mean over all test sequences and seeds.
Fig.~\ref{fig:deformation-phantom} shows the phantoms.}
\label{fig:deformation}
\end{figure*}

\begin{figure*}[!t]
\centering
\includegraphics[width=\textwidth]{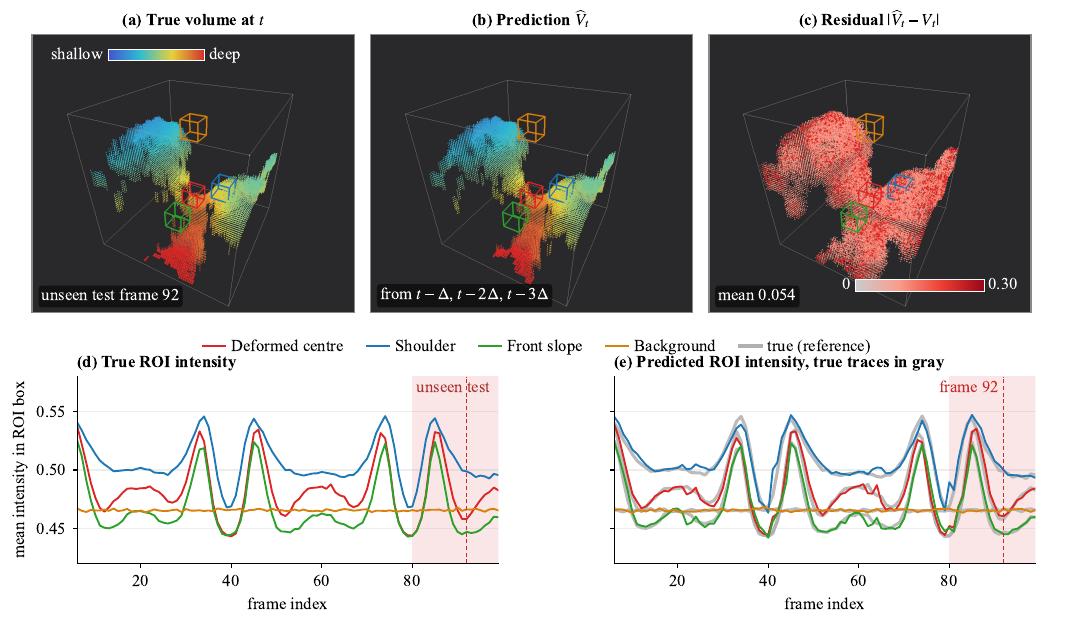}
\caption{Predicted volume over time: it keeps the measured texture and follows every loading cycle, including the unseen test period.
(a)--(c)~True volume, predicted volume and their absolute residual $|\Vhat_t - V_t|$ (gray-to-red color map) at an unseen test frame.
(d),~(e)~Mean intensity in each region of interest (boxes in (a)--(c)) over the recording.
True traces are repeated in gray behind the prediction.
Shading marks frames never seen in training or model selection.}
\label{fig:prediction}
\end{figure*}

We first evaluate the prediction model in stop-and-scan acquisition.
Three results summarize the accuracy over the $2$\,s delay.
First, over the superficial tissue layer (about $1$\,mm deep, \appref{sec:where}) the predicted 3D motion differs from the true motion (registered to the future volume) by $0.13$--$0.17$\,mm in real time ($0.71$--$0.80$ voxels), against $0.34$--$0.77$\,mm for the delayed volume and $0.16$--$0.22$\,mm for constant velocity.
The real-time pipeline has the lowest error on all four recordings (\appref{sec:where}).

Second, the tissue boundary lies $3.2$--$5.0\times$ closer to the truth than in the delayed volume with iterative registration, and $3.4$--$5.2\times$ closer in real time (Table~\ref{tab:accuracy}).
With iterative registration, the boundary error is $0.41$--$0.74$ voxels ($0.033$--$0.060$\,mm), against $1.44$--$2.94$ voxels for the delayed volume.
It is smaller than that of the delayed volume on all $14$ unseen test sequences of every recording and with every seed, and its standard deviation across three seeds is at most $0.01$ voxels.
The real-time prediction has the lowest boundary error on all four \emph{ex vivo} stop-and-scan recordings and the iterative one on three (Table~\ref{tab:accuracy}).

Third, the intensity error of the whole predicted volume (RMSE $0.071$--$0.079$ in real time, delayed volume $0.084$) is within about $0.005$ of what the true future motion itself achieves ($0.071$--$0.077$, Table~\ref{tab:volumetric}), because speckle, which changes between volumes, sets the lower limit.

The major improvement over the delayed volume comes from measuring the motion.
Over a $2$\,s delay, most of the error of the delayed volume is motion that is already under way and continues, which registration captures directly.
Constant-velocity extrapolation of the registered motion, the first term of Eq.~(\ref{eq:forecast}) without the learned correction, is already $2.1$--$4.8\times$ closer than the delayed volume.

Moreover, the learned correction improves on constant velocity most under compression ($0.74$ against $0.95$ on chicken, $0.45$ against $0.69$ on porcine), where constant velocity, which keeps the latest speed, overshoots a surface that slows down near a turning point of the loading (signed error $+1.04$ against $-0.05$ voxels on chicken, mean of three seeds).
It also outperforms a damped constant velocity fitted to each recording on both compression recordings, lower by $0.14$ voxels on chicken and $0.20$ on porcine (95\,\% CI $[0.07, 0.21]$ and $[0.12, 0.28]$, $p < 0.01$), and a Kalman filter on the surface height, which sees only the surface, is $1.7$--$2.3\times$ worse than constant velocity of the registered motion.

By contrast, the end-to-end image-space networks perform worse than our proposed framework.
They take only the raw past volumes and are trained on intensity error.
Across three backbones, two resolutions and four \emph{ex vivo} recordings they reduce the tissue intensity error by $13$--$33\,\%$, but bring the boundary significantly closer than the delayed volume in only $6$ of $24$ cases and leave it farther away in $9$.
On chicken compression their output does not change when the history is replaced by the last frame repeated, i.e.\ they smooth the newest volume and ignore the motion (\appref{sec:image}).
Qualitatively, Figs.~\ref{fig:deformation} and~\ref{fig:prediction} show the proposed prediction over the unseen test period.

\noindent
\textbf{Real-time prediction (trained per specimen):}
\label{sec:realtime}
We next test whether the real-time pipeline keeps the accuracy of the iterative pipeline while running within one OCT raster.
The prediction takes $3.2$\,ms per new volume (Table~\ref{tab:accuracy}), $0.7\,\%$ of the $0.471$\,s raster, against about $150\,\%$ with iterative registration.
The first planner action follows after $5.1$\,ms, and with $10$ planner updates per volume ($1.9$--$3.3$\,ms each) prediction and planning take $22$--$36$\,ms, at most $7.6\,\%$ of the raster.
Only the real-time pipeline therefore keeps pace with continuous acquisition.
It also has a lower error than the iterative pipeline on all four \emph{ex vivo} recordings in both acquisition modes (Table~\ref{tab:accuracy}), significantly on chicken twisting in stop-and-scan (lower by $0.04$ voxels, 95\,\% CI $[0.02, 0.07]$, $p = 0.002$).
At a longer delay of $4$\,s it is lower on three of four recordings (\appref{app:realtime-4s}).

\begin{table*}[t]
\centering
\caption{Simulated motion planning on unseen test frames (success rate, \%, with obstacle contact, \%, in parentheses)}
\label{tab:planning}
\footnotesize
\setlength{\tabcolsep}{3pt}
\begin{tabular}{llccccOOc}
\toprule
Task & Recording & Delayed & CNN-LSTM & Surf.-only & CV & Ours, iter. & Ours, real-time & True tissue \\
\midrule
Approach and hold & Chick., comp. & 45 & 40 & -- & \textbf{65} & \textbf{65} & \textbf{65} & 65 \\
 & Chick., twist & 55 & 60 & -- & \textbf{100} & \textbf{100} & \textbf{100} & 100 \\
 & Porc., comp. & 45 & 85 & -- & \textbf{100} & \textbf{100} & \textbf{100} & 100 \\
 & Porc., twist & 40 & 40 & -- & \textbf{95} & \textbf{95} & \textbf{95} & 100 \\
\addlinespace
Standoff scan & Chick., comp. & 50 & 35 & -- & 65 & \textbf{75} & \textbf{75} & 95 \\
 & Chick., twist & 60 & 55 & -- & \textbf{95} & \textbf{95} & 90 & 85 \\
 & Porc., comp. & 85 & 80 & -- & \textbf{100} & \textbf{100} & \textbf{100} & 95 \\
 & Porc., twist & 80 & 60 & -- & \textbf{100} & \textbf{100} & \textbf{100} & 100 \\
\addlinespace
Subsurface goal & Chick., comp. & 30 (20) & -- & 35 (15) & 90 (5) & 90 (5) & \textbf{95 (0)} & 100 (0) \\
and obstacle & Chick., twist & 60 (15) & -- & \textbf{95 (5)} & 90 (5) & \textbf{95 (5)} & \textbf{95 (5)} & 100 (0) \\
 & Porc., comp. & 10 (10) & -- & 5 (5) & 70 (5) & \textbf{85 (0)} & \textbf{85 (0)} & 100 (0) \\
 & Porc., twist & 45 (10) & -- & 70 (10) & \textbf{85 (0)} & 80 (0) & 75 (10) & 100 (0) \\
\bottomrule
\end{tabular}
\tablenote{Success rate (\%) over 20 seeds per condition. Everything except the planner's belief about the tissue is held fixed. Subsurface goal and obstacle: the tool needs to reach and hold a material point 6 voxels below the surface without touching a structure of radius 2.5 voxels centered 6 voxels from it, both moving with the tissue. The share of trials that touched the structure (\%) is in parentheses. CNN-LSTM: end-to-end image-space prediction. Surf.-only: the delayed points moved in depth by the Kalman prediction of the surface height. CV: constant velocity. Ours, iter./real-time: proposed prediction with iterative/learned registration (trained per specimen). --: not run. All beliefs from one run (prediction networks of seed $0$). Pooled over the 12 conditions, the real-time prediction lowers collisions and obstacle contacts from $17.5$ to $6.3\,\%$ and raises success from $50$ to $90\,\%$ (true tissue $95\,\%$). Shaded: proposed method (ours).}
\end{table*}

\subsection{Evaluation of OCT continuous acquisition}
\label{sec:continuous}
We further test the framework in continuous acquisition, a more realistic scenario.
The deployment requires the framework to generalize from the controlled stop-and-scan protocol to continuous acquisition started at random moments.
Every test sequence draws its target, its horizon ($0.47$--$1.88$\,s) and both history intervals ($0.47$--$1.41$\,s) at random within the unseen test take, giving $96$--$104$ sequences per condition.
The model is trained on sequences drawn the same way.

\begin{figure*}[!t]
\centering
\includegraphics[width=\textwidth]{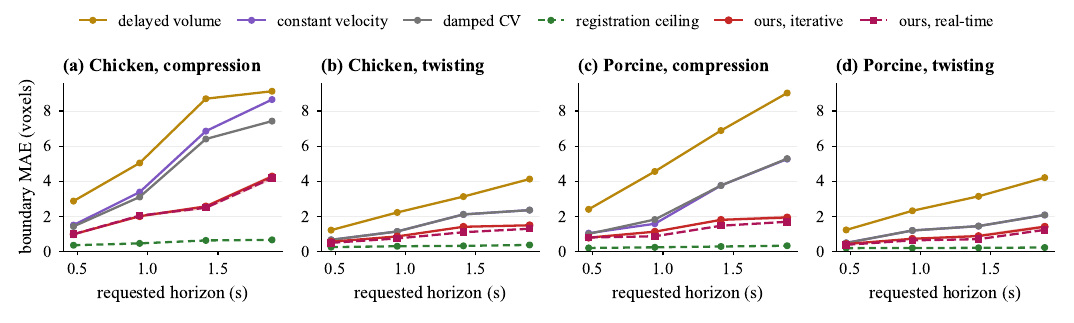}
\caption{Boundary error against the prediction horizon in continuous acquisition (\emph{ex vivo}).
The proposed prediction stays below every baseline at every horizon, its margin over constant velocity grows with the horizon, and the real-time pipeline matches or improves on the iterative one.
All panels share one vertical axis, so the four recordings compare directly.
Iterative curves give the mean over three seeds, with the band spanning them.
\appref{sec:continuous-app} shows the deformation states of all takes.}
\label{fig:continuous}
\end{figure*}

The proposed real-time prediction shows the lowest error estimate on every condition (Table~\ref{tab:accuracy}), $2.7$--$4.8\times$ below the delayed volume and $1.7$--$2.4\times$ below constant velocity.
Its advantage over constant velocity grows with the horizon (Fig.~\ref{fig:continuous}). At $1.88$\,s on porcine compression, its error is $1.93$ voxels against $5.26$ for constant velocity and $9.03$ for the delayed volume.
Without the measured motion the same model is worse than the delayed volume on every recording.
With the registration network fine-tuned and the prediction network retrained on the training takes, the real-time pipeline has lower error than the iterative one on all four conditions (Table~\ref{tab:accuracy}).
The unseen test takes start at new phases of the loading but revisit deformation states seen in training, so the study tests new timing, not new deformation (\appref{sec:continuous-app}).

\begin{figure*}[!t]
\centering
\includegraphics[width=\textwidth]{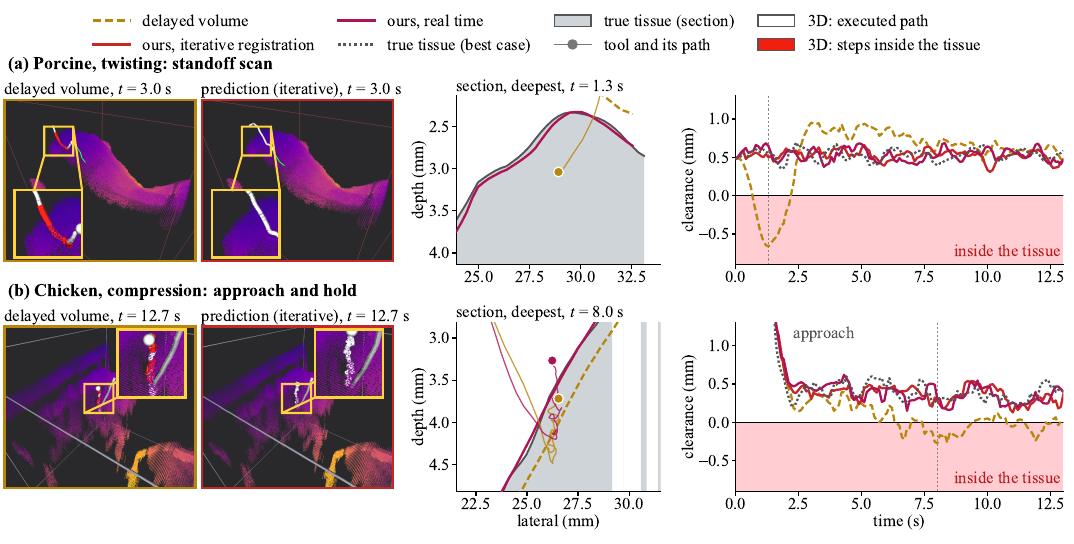}
\caption{
Tool clearance on the delayed versus the predicted volume.
(a),~(b)~One trial each, run from the same seed and differing only in the planner's belief.
Left: 3D planning view of the delayed and the predicted run (true superficial layer colored by depth, executed path white, steps inside the tissue red, local views magnifying the same region of both runs).
Middle: side-view section through the tool at the delayed run's deepest penetration, with true tissue (gray), delayed belief (dashed), proposed predictions (solid) and each run's tool and path.
Depth is scaled, and the axes give the true scale.
Right: the tool's height above the true surface over time for every belief.
Below zero is inside the tissue, and the dotted line marks the section.
Both proposed beliefs stay clear, as close to the surface as on the true tissue. 
}
\label{fig:planning}
\end{figure*}

\subsection{Volumetric motion planning on the predicted tissue}
\label{sec:planning}
Given the pre-trained volumetric prediction model, we further evaluate the GPU motion planner on the predicted volumes.
Three results summarize planning on the prediction, in simulation on recorded OCT data. First, the real-time prediction lowers the rate of collisions and obstacle contacts from $17.5$ to $6.3\,\%$ and raises task success from $50$ to $90\,\%$ (constant velocity alone $88\,\%$, true tissue $95\,\%$, pooled over the $12$ conditions of Table~\ref{tab:planning}). 
Second, planning on the real-time and the iterative predictions shows no significant difference. 

Third, when the goal lies beneath the tissue surface, only the predicted volumes (constant velocity and ours) succeed reliably ($84$--$88\,\%$ against $51\,\%$ for the surface-only prediction).
Because the GPU planner simulates every candidate motion inside the predicted volume, a more accurate belief can lead to safer motion.

On the two surface tasks (approach-and-hold and standoff-scan), the prediction matches or exceeds the success rate on the true tissue in six of eight conditions with either registration (Table~\ref{tab:planning}).
Where the delayed belief succeeds on fewer than half the seeds, the prediction succeeds on $65$--$100\,\%$.
Constant velocity matches the prediction on approach-and-hold, whose standoff tolerates its error, whereas inside compressed tissue the correction adds a small gain that is not significant (porcine compression $85$ against $70\,\%$, McNemar's test, $p = 0.45$, Table~\ref{tab:planning}).
Real-time and iterative predictions show no significant difference in success (McNemar's test).
In contrast, a learned end-to-end image prediction (CNN-LSTM) plans no better than the delayed volume (mean success $57$ against $58\,\%$).

As shown in Fig.~\ref{fig:planning}, the delayed belief holds the surface where it was $2$\,s earlier, so the planner keeps its standoff from a surface that is no longer there. As a result, the tool is driven $0.66$\,mm into the twisting tissue and $0.27$\,mm into the compressed one, while planning on the real-time prediction keeps it $0.38$ and $0.15$\,mm clear, as close as on the true tissue ($0.35$ and $0.22$\,mm).
More trials are in \appref{app:planning}.

When the goal and the obstacle lie inside the tissue (Table~\ref{tab:planning}), the prediction succeeds in $85$--$95\,\%$ of the trials on three of four recordings (true tissue $100\,\%$), and in $75$--$80\,\%$ on porcine twisting, where constant velocity is best ($85\,\%$).
Under twisting the interior moves almost rigidly with the boundary, so a surface-only belief is nearly as good.
Under compression it is not. The surface-only belief is no better than the delayed volume ($35$ against $30\,\%$ on chicken, $5$ against $10\,\%$ on porcine) while the prediction reaches $85$--$95\,\%$.
This is where predicting the volume, not only the surface, matters.

\section{Discussion}
\label{sec:discussion}
\subsection{Accuracy and feasibility of the prediction framework}
In this work, we proposed a registration-and-correction deep neural network framework for 4D OCT volumetric prediction under tissue deformation.
The registration measures how the tissue has deformed, non-rigidly, and its constant-velocity continuation, with a small learned correction, predicts how that deformation changes over the cycle.
The registration module turns the volumes into a motion field that can be predicted. The registration ceiling, the error that remains when registration is given the true future volume, is $0.25$--$0.63$ voxels, against $0.41$--$0.74$ for the prediction (Table~\ref{tab:accuracy}). Predicting the future therefore adds only $0.11$--$0.19$ voxels of error.
Most of the remaining error is present even when the future is known.
Because the network starts as constant velocity and learns only a correction, the measured motion gives most of the gain over the delayed volume. The correction itself is specific to the recording, and a network applied to another recording is worse than constant velocity in $11$ of $12$ pairs (\appref{sec:transfer}).
The learned correction contributes unevenly. It lowers the boundary error clearly on compression but not on twisting (Table~\ref{tab:accuracy}, chicken twisting $0.53$ against $0.50$ for damped constant velocity).
In stop-and-scan, its gain comes from the newest volume, which likely shows the phase of the loading cycle, rather than from the motion inputs (\appref{sec:backbones}).

In addition, a volumetric, non-rigid prediction is needed.
Prior work predicted one rigid displacement vector per region of interest from 4D OCT~\cite{bengs2020forecasting}.
Given the \emph{true} future motion, the best single rigid translation of the whole tissue leaves the boundary $1.28$--$2.58$ voxels from the truth at $s = 2$, worse than no motion on both twisting recordings ($1.44$--$2.94$, Table~\ref{tab:accuracy}), and the best translation of every $32^3$ region is still worse than the proposed prediction, which does not know the future in seven of eight conditions (\appref{sec:rigid}).

\begin{figure}[!t]
\centering
\includegraphics[width=\columnwidth]{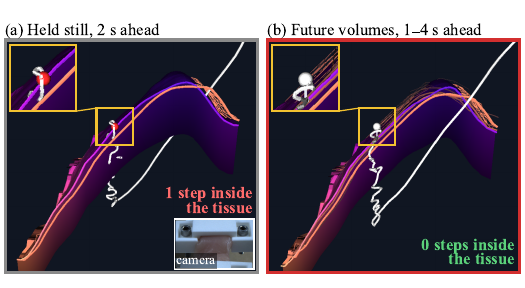}
\caption{Planning further ahead on predicted future volumes.
One trial of the stress task on chicken compression (the tool holds $3$ voxels above a surface that rises toward it), planned with two beliefs from the prediction with iterative registration, shown at the step where the first run enters the tissue ($t = 11.8$\,s).
(a) The planner checks each candidate motion against one fixed volume predicted $2$\,s ahead.
(b) The planner checks each candidate motion against the volume predicted for the time the tool gets there (faint layers at $1$, $2$ and $4$\,s ahead).
True superficial layer colored by depth, belief as orange mesh, executed path white, step inside the tissue red.
Local views magnify the same region of both runs.
The camera image in (a) shows the specimen at the nearest volume.}
\label{fig:lookahead}
\end{figure}

\subsection{Integrated AI framework for real-time medical robotics}
Our proposed framework connects two steps. The measured volumes are turned into a predicted volume, and the GPU planner simulates candidate tool motions inside that predicted volume.
Both run within one OCT raster, with $3.2$\,ms to turn a new volume into a predicted volume and its tissue region and $1.9$\,ms per MPPI update (Section~\ref{sec:realtime}).
Moreover, the prediction can be queried again at any horizon within the trained range ($2$--$6$\,s, \appref{app:long-horizon}) without new registration, so the planner can also look ahead on the tissue predicted for several future times.
On chicken compression, where the tissue rises toward the tool by more than the standoff, planning on these future volumes reduced collisions from $27$ to $5\,\%$ ($15$ to $0\,\%$ in real time, collisions in $3$ and $0$ of $20$ trials, not significant, Fig.~\ref{fig:lookahead}), with smaller changes elsewhere.
With the real-time prediction, planning on future volumes also lowered collisions on the standard approach-and-hold task on chicken compression from $30$ to $15\,\%$ (collisions in $6$ and $3$ of $20$ trials, not significant), and it added a few collisions on porcine compression (\appref{app:long-horizon}).
The speed of both steps suggests a clinical workflow in which the OCT observes the tissue for a few loading cycles during the procedure and both networks are trained once (about $10$\,min on one GPU in our experiments). 
The frozen predictor and planner then guide the robot for the rest of the procedure.
However, the robot is a repeatable surrogate, slower and more regular than respiration, and realistic physiological motion was not evaluated and is left for future work. 

\subsection{Limitations and future work}
\label{sec:limitations}
This work has three main limitations, in deployment, in the time span tested, and in the type of motion.
First, deployment is emulated. The networks are trained offline and run on the recorded volumes at real-time speed, but no training or prediction ran live during acquisition.
Second, generalization is shown only for the period right after training (the last half period of each stop-and-scan recording, one take of about $20$\,s in continuous acquisition).
Drift over a long procedure (tissue fatigue, changing respiratory patterns) is untested.
Third, the method assumes the deformation repeats, so aperiodic or newly appearing motion is outside what it learns.
A loading speed or amplitude outside the observed cycles, and motion that is fast relative to the volume rate, are untested.
The learned correction relies on deformation states seen in training, whereas the constant-velocity part does not.
Beyond these, the networks are trained per specimen (networks trained on other recordings do not transfer, \appref{sec:transfer}), so the observation phase cannot be skipped.

In addition, the planning evaluation is a simulation on real recorded data (Fig.~\ref{fig:planning}), so a sim-to-real gap remains. A point agent moves through the recorded volumes, with the true measured tissue as the obstacle.
In addition, as no physical robot experiments were performed for the motion planning module, the tool dynamics, contact forces and the latency of a real controller are not included.
A prediction from past motion is expected to lag when motion starts abruptly, and a warp moves existing intensities but cannot create new ones (tissue entering the field of view, reflectivity changing under compression).
Both limits apply to any method that predicts from past measurements.
Each condition is one specimen recorded in a single session without remounting, so the statistics are within one recording.

In continuous mode the tissue deforms during a raster, so the reference volume itself mixes slightly different times.
The model also uses only three past volumes.
Longer histories need a wider input layer and retraining, and are untested.
\par 
Future work follows from these limits. It includes pre-training across specimens so that the observation phase is shorter, online updating as each new volume supplies its own training target, addressing the sim-to-real gap with closed-loop trials in which the robot executes the planned motion during online deployment, and studies of \emph{in vivo} respiratory motion in clinical and medical-robotics settings.
In summary, the broader vision for this research is an OCT-guided robot that observes the tissue, learns how it moves, and acts on where the tissue will be beneath the surface as well as on it.

\section{Conclusion}
In this work, we presented an AI-guided framework that predicts the volumetric, intrinsic deformation of tissue in 4D OCT and a planner that acts on the prediction, both tested in emulated online deployment.
The framework has two modules. A registration-and-correction module measures the past deformation field by tissue-restricted registration and learns a correction to its extrapolation, which turns a delayed OCT volume into an estimate of the future volume.
The predicted boundary is $3$--$5\times$ closer to the truth than the delayed volume, and it remains the lowest-error estimate in continuous acquisition on \emph{ex vivo} tissue.
An online-learning module trains a learned registration on the first two loading periods of a specimen, so that the prediction takes $3.2$\,ms per volume, with accuracy comparable to the iterative pipeline (deployment emulated offline).

We also evaluated the learned framework on the motion planning tasks. 
In simulated online planning on the recorded volumes, the planner checks each candidate tool motion against the data-driven prediction of the volumetric deformation field, including targets beneath the surface, and comes close to planning on the true tissue ($90$ against $95\,\%$ success).

As an initial prototype, this study is limited by emulated deployment, specimen-specific training, and periodic motion slower than respiration.
Nevertheless, the results indicate that a robot guided by 4D OCT can act on the anticipated state of the tissue, both at and beneath the surface, rather than on a delayed observation.
Future work will investigate pre-training across specimens to shorten the observation phase, online model updating as new volumes are acquired, and closed-loop robotic validation under \emph{in vivo} respiratory motion.
Although conducted in a well-controlled robotic OCT setting, this work explores the feasibility of predicting intrinsic tissue deformation in 4D OCT and planning on the prediction, an approach that may extend to the broader problem of modeling repetitive, intrinsic deformation of soft biological tissues in biomedical engineering and medical robotics.

\section*{Acknowledgment}   

Thanks Michael and Yilin for the support of the phantom implementation. 


\clearpage
\appendices
\section{Unsupervised Tissue-Region Extraction}
\label{app:layer}
The tissue region of Section~\ref{sec:layer} is extracted from a volume $V \in [0,1]^{N^3}$, axes $(x, y, z)$ with $z$ depth (parameters in Table~\ref{tab:layer-params}):

\begin{enumerate}
\item \textbf{Smooth.} $\tilde V = \mathrm{boxfilter}_{w}(V)$.
\item \textbf{Threshold.} $\tau$ by~\eqref{eq:threshold} over the subsample $\tilde V[::2,\,::2,\,z_0::2]$, which excludes the bright acquisition artifact in the first depth slices. The mask is $M = \tilde V > \tau$.
\item \textbf{Mask borders.} $M$ is false for $z < z_0$ and within $3$ voxels of the lateral borders.
\item \textbf{Depth-run erosion.} A voxel survives only inside a run of at least $r$ consecutive supra-threshold voxels along $z$ (a min-pool along depth), which removes isolated speckle.
\item \textbf{Surface.} $\mathcal{S}(x,y)$ is the first surviving voxel of each lateral column (columns with none are invalid), smoothed by a masked $5\times5$ average.
\item \textbf{Region.} $\{(x,y,z) : \mathcal{S}(x,y) \le z < \mathcal{S}(x,y) + T\}$.
\end{enumerate}
All sizes scale with $N/128$, so a $256^3$ volume is described by the same physical layer.

\begin{table}[h]
\centering
\caption{Tissue-region extraction parameters at $N = 128$}
\label{tab:layer-params}
\small
\begin{tabular}{llc}
\toprule
Symbol & Meaning & Value \\
\midrule
$w$ & box filter width & $5$ \\
$k$ & MAD multiplier in~\eqref{eq:threshold} & $5.0$ \\
$z_0$ & depth slices skipped & $12$ \\
$r$ & minimum depth run & $3$ \\
$T$ & layer thickness & $12$ \\
--- & lateral border masked & $3$ \\
--- & surface smoothing kernel & $5 \times 5$ \\
\bottomrule
\end{tabular}
\tablenote{$z_0$: the top $12$ depth slices ($0.97$\,mm) hold a bright acquisition artifact present in every volume.
The tissue surface always lies below them.
$T$: the tissue region is the $0.97$\,mm below the detected surface, the superficial layer that is resolved in every recording.}
\end{table}

\textbf{Sensitivity to the threshold.} Lowering $k$ from $5$ to $2.5$ detects more of the surface (on chicken compression $47.4$ to $75.7\,\%$ of the lateral field in the unseen test frames) and makes the ratio of delayed to predicted boundary error larger. The ratio is  $4.0\times$ (delayed $2.94$ against predicted $0.74$ voxels) at $k = 5$ and $4.6$--$4.8\times$ for every $k < 5$.
The strict setting therefore understates the gain.
A fixed cut at $0.55$ gives nearly the same operating point (ratio $3.7\times$).
The adaptive rule is kept because it corrects for gain differences between sessions.
For the phantoms, $k$ is chosen by the coverage rule of \appref{app:phantoms}.

\section{Intensity Normalization of the OCT Volumes}
\label{app:normalisation}
Each recording is scaled once before training (Section~\ref{sec:statistics}) by
\begin{equation}
V' = \mathrm{clip}\!\left(\frac{V - q_{0.1}}{q_{99.9} - q_{0.1}},\; 0,\; 1\right),
\end{equation}
where $q_x$ is the $x$th percentile of a sample of $200\,000$ voxels per frame, pooled over the training frames.
A single map is used for all frames of a recording, so that intensity changes across frames are preserved.
The $0.1$th and $99.9$th percentiles serve as robust end points, because the extreme values are set by rare specular returns and noise-floor voxels.

\section{Iterative Deformable Registration}
\label{app:registration}
The iterative registration of Section~\ref{sec:registration} is the reference and the training target of the learned one.
The displacement $D$ from a moving volume $B$ to a fixed volume $A$ is a control-grid field optimized coarse-to-fine (Table~\ref{tab:reg-schedule}), such that $\mathcal{W}(B, D) \approx A$. The fixed volume is always the newer one. For $D_1$, $A = V_{t-s}$ and $B = V_{t-2s}$. For $D_0$, $A = V_{t-2s}$ and $B = V_{t-3s}$.
The objective is
\begin{equation}
\min_{\theta} \; -\,\mathrm{NCC}_{\mathrm{local}}\bigl(\mathcal{W}(B, \phi_\theta),\, A;\, w\bigr)
\;+\; \lambda_{\mathrm{sm}} \sum_{d} \operatorname{mean}\bigl[ (\nabla_d \theta)^2 \bigr] ,
\end{equation}
with $\theta$ the control grid, $\phi_\theta$ its dense field, $\nabla_d$ a forward difference and $w$ the indicator of the \emph{fixed} volume's tissue region dilated by $4$ voxels.
The smoothness weight is $\lambda_{\mathrm{sm}} = 0.1$.
Three levels take $0.71$\,s per pair.

\begin{table}[h]
\centering
\caption{Registration schedule}
\label{tab:reg-schedule}
\footnotesize
\setlength{\tabcolsep}{3pt}
\begin{tabular}{ccccc}
\toprule
Level & Resolution $N_\ell$ & Control grid $G_\ell$ & Iterations & Blur $\sigma_\ell$ \\
\midrule
1 & $32$  & $8$  & $80$ & $1.0$ \\
2 & $64$  & $16$ & $60$ & $0.7$ \\
3 & $128$ & $32$ & $40$ & $0.5$ \\
\bottomrule
\end{tabular}
\tablenote{Adam at learning rate $0.25$, each level initialized from the previous one.}
\end{table}

\section{Network Architectures}
\label{app:architectures}
\begin{figure*}[t]
\centering
\includegraphics[width=\textwidth]{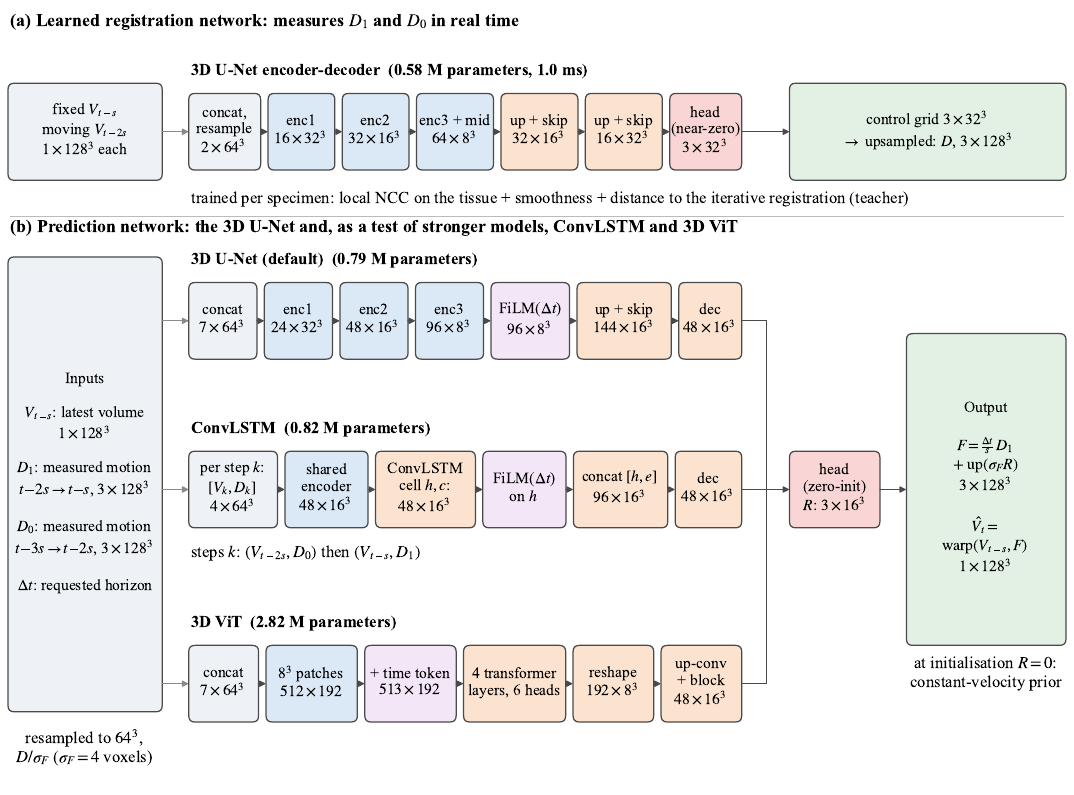}
\caption{Registration and prediction network architectures, with every tensor shape.
(a)~The learned registration network: a 3D U-Net ($0.58$\,M parameters, $1.0$\,ms) maps the fixed and moving volume to a $3\times32^3$ control grid, upsampled to the dense displacement field $D$.
(b)~The three backbones of the proposed prediction network: the 3D U-Net (the method) and, to test whether a stronger temporal or global model helps, a ConvLSTM and a 3D ViT.
All three share the inputs (left, resampled to $64^3$ and scaled by $\sigma_F$), the horizon $\Delta t$ (FiLM in the U-Net and ConvLSTM, a time token in the ViT), the zero-initialized head that predicts the coarse correction $R$ on a $16^3$ grid, and the output path (right), which adds the upsampled $R$ to the constant-velocity prior and warps the latest volume by the result.
Only the block between them differs.
Channels $\times$ grid size are given for every stage.
}
\label{fig:architectures}
\end{figure*}

Fig.~\ref{fig:architectures} shows the learned registration network and the three backbones of the prediction network with every tensor shape.
Table~\ref{tab:arch-unet} lists the default backbone.

\begin{table}[h]
\centering
\caption{Proposed prediction network, default backbone}
\label{tab:arch-unet}
\footnotesize
\setlength{\tabcolsep}{3pt}
\begin{tabular}{llcc}
\toprule
Stage & Operation & Channels & Grid \\
\midrule
input  & concat $[V_{t-s}, D_1/\sigma_F, D_0/\sigma_F]$ & $7$ & $64^3$ \\
enc1   & block, stride $2$ & $24$  & $32^3$ \\
enc2   & block, stride $2$ & $48$  & $16^3$ \\
enc3   & block, stride $2$ & $96$  & $8^3$ \\
time   & FiLM from $\Delta t$ embedding & $96$ & $8^3$ \\
up     & trilinear to $16^3$ & $96$ & $16^3$ \\
dec    & block on $[\mathrm{up}, \mathrm{enc2}]$, stride $1$ & $48$ & $16^3$ \\
head   & Conv3d, \textbf{zero-initialized} & $3$ & $16^3$ \\
\midrule
output & $R\sigma_F$ upsampled, $+$ prior & $3$ & $128^3$ \\
\bottomrule
\end{tabular}
\tablenote{A \emph{block} is Conv3d--GroupNorm--SiLU--Conv3d--GroupNorm--SiLU ($3\times3\times3$, padding $1$, no bias, stride on the first convolution only, $8$ groups).
Width $c = 24$ (channels $c$, $2c$, $4c$, decoder block input $6c$), $0.79$\,M parameters.
$\sigma_F = 4$ voxels ($0.5$ voxels per frame in the velocity variant).}
\end{table}

The horizon $\Delta t$ is embedded into a scale and a shift of the bottleneck (FiLM).
The head is zero-initialized, so at the start of training $R \equiv 0$ and the output equals the constant-velocity prior exactly (Fig.~\ref{fig:modules}(B)).
The alternative backbones change only the encoder--decoder. They are a 3D convolutional LSTM over the history ($0.82$\,M parameters) and a 3D ViT on cubic patches with learned positional encodings ($2.82$\,M).
The end-to-end image-space baselines (CNN-LSTM, U-Net, ViT) take the same three history volumes and predict a displacement field applied by the same warp, without the measured motion.

\section{Training Objective and Settings}
\label{app:training}
The terms of~\eqref{eq:loss} are, with $w$ the region weight (the dilated tissue regions of the target and the newest history volume), $F$ the predicted field, $D^\star$ the registered displacement from $V_{t-s}$ to $V_t$ and $\mathcal{W}$ the warp:
\begin{align}
\mathcal{L}_{\mathrm{epe}} &= \frac{\sum w \, \| F - D^\star \|_2}{\sum w} , \\
\mathcal{L}_{\mathrm{ncc}} &= 1 - \mathrm{NCC}_{\mathrm{local}}\bigl(G_\sigma \Vhat_t,\; G_\sigma V_t;\, w\bigr), \\
\mathcal{L}_{\mathrm{dice}} &= 1 - \frac{2 \sum w\, \sigma_\tau(\Vhat_t)\, \sigma_\tau(V_t)}
{\sum w\, \sigma_\tau(\Vhat_t) + \sum w\, \sigma_\tau(V_t)} , \\
\mathcal{L}_{\mathrm{smooth}} &= \sum_{d \in \{x,y,z\}} \operatorname{mean}\bigl[ (\nabla_d R)^2 \bigr] ,
\end{align}
with $G_\sigma$ a Gaussian blur ($\sigma = 1$) and $\sigma_\tau(V) = \mathrm{sigmoid}\bigl((\tilde V - \tau)/0.01\bigr)$ a differentiable tissue mask on the box-filtered volume $\tilde V$ at the threshold of~\eqref{eq:threshold}, computed on the target and detached.
Settings are in Table~\ref{tab:training}.
The image-space baselines use the same split and sequences, AdamW at $8\times10^{-5}$, an intensity loss weighting tissue against background $1 : 0.05$ and a smoothness weight $0.08$.

\begin{table}[h]
\centering
\caption{Training settings}
\label{tab:training}
\footnotesize
\setlength{\tabcolsep}{3pt}
\begin{tabular}{ll}
\toprule
Setting & Value \\
\midrule
Optimizer & AdamW, weight decay $10^{-4}$ \\
Learning rate & $10^{-4}$, cosine annealed to $2\times10^{-6}$ \\
Epochs & $40$ \\
Batch & $1$ sequence \\
Loss weights & $\lambda_f = 1.0$, $\lambda_n = 1.0$, $\lambda_d = 0.5$, $\lambda_s = 0.1$ \\
Working resolution & $128^3$, network input $64^3$, correction $16^3$ \\
Training intervals $s$ & $\{2, 4, 6\}$ frames \\
Training samples & $102$ ($37{+}34{+}31$ over the intervals) \\
Validation samples & $37$, interval $2$ \\
Model selection & lowest validation boundary MAE \\
Seeds & $0$, $1$, $2$, mean $\pm$ s.d. \\
Precision & float32 \\
\bottomrule
\end{tabular}
\tablenote{Identical for every stop-and-scan variant and backbone (the ablations use seeds $0$--$2$).
The continuous-mode models (Section~\ref{sec:continuous}) use the velocity variant, $25$ epochs and randomly timed sequences, with history intervals of $1$--$3$ rasters and horizons of $1$--$4$ rasters.
The learned registration network is trained for $30$ epochs (AdamW, learning rate $2\times10^{-4}$) on volume pairs whose fixed volume lies in frames $0$--$69$.
Frames $70$--$79$ serve only to check, after each epoch, that the network does not overfit (the network kept was from epoch $28$--$30$ of $30$).}
\end{table}

\textbf{Ablation variants.} \emph{Global loss}: $w \equiv 1$.
\emph{No motion input}: $D_1, D_0$ set to zero, which also removes the constant-velocity prior.
\emph{No motion input, prior kept}: $D_1, D_0$ set to zero at the network input only, so the prediction is still constant velocity plus a correction, computed from $V_{t-s}$ and $\Delta t$ alone.
\emph{No motion term}: $\lambda_f = 0$.
\emph{Velocity parameterization}: motion inputs divided by their own intervals, so history interval and horizon may differ (used for continuous acquisition).

\section{Evaluation Metrics and Statistical Tests}
\label{app:metrics}
\label{app:statistics}
With $\mathcal{S}$, $\hat{\mathcal{S}}$ the true and estimated surfaces and $M$, $\hat M$ the tissue regions:
\begin{itemize}
\item \textbf{Boundary MAE}~\eqref{eq:surface-mae}, in voxels.
The \textbf{deformed-region MAE} restricts it to the columns whose true surface is deeper than its $75$th percentile.
\item \textbf{Region Dice} $2|M \cap \hat M| / (|M| + |\hat M|)$, and \textbf{missing columns}, the share of columns valid in the truth where the estimate has no surface.
\item \textbf{Tissue-only RMSE}, the intensity error over voxels where the target exceeds $0.55$, for comparability with image-prediction work.
The masks differ by design. The boundary metrics are defined per lateral column, on the detected surface, because they measure where the tissue is. The intensity metric is defined per voxel, on a fixed intensity mask that does not depend on any surface detector, so every estimate is scored on the same voxels.
\item \textbf{True future motion}: the iterative registration (\appref{app:registration}) of the newest volume $V_{t-s}$ to the true future volume $V_t$, the same registration that measures the past motion.
It is the reference of the 3D motion error, the registration ceiling and the best rigid fits for every estimate, and the target of the motion term in the iterative pipeline.
The real-time pipeline is trained on its learned registration throughout, but evaluated against the same iterative reference.
\item \textbf{3D motion error}, the mean distance between the predicted displacement and the true future motion over the target's tissue region dilated by $4$ voxels, in mm with the anisotropic voxel.
\end{itemize}
A frame with no detected tissue is excluded from the mean, not scored as zero error.
The statistical tests are:
\begin{itemize}
\item \textbf{Bootstrap intervals}: percentile bootstrap over per-sequence values, $20\,000$ resamples for the intervals in the main text and $2000$ for the moving-block intervals of Table~\ref{tab:continuous-stats}.
\item \textbf{Paired Wilcoxon signed-rank} between estimates on the same sequences (two-sided, exact for the tests of the proposed pipelines and the marker test, and with the normal approximation and tie correction for the planning, phantom-baseline and image-network tests).
In continuous acquisition, where the random sequences of a take share target volumes, the exact test is used with each unseen test volume as one unit (Table~\ref{tab:continuous-stats}).
\item \textbf{McNemar's test} (exact binomial on discordant pairs) for paired planner success.
\item \textbf{Benjamini--Hochberg} false discovery rate control at $\alpha = 0.05$ within each family of comparisons.
\item \textbf{Seeds}: mean $\pm$ standard deviation over three seeds, never pooled with sequence-level variation.
For the tests, each sequence's error is first averaged over the seeds, so each recording contributes one test per comparison.
\end{itemize}

\section{Additional Results for the Volumetric Prediction}
\label{app:results}

\subsection{Deformed region and superficial tissue layer}
\label{sec:where}
In the deformed region (Table~\ref{tab:secondary}) the delayed volume errs by $1.82$--$4.44$ voxels and the prediction by $0.49$--$0.80$ ($2.9$--$5.6\times$ less, mean of three seeds), and region Dice rises from $0.65$--$0.83$ to $0.83$--$0.94$.
The signed error shows why the learned correction helps only under compression. On chicken compression the delayed volume places the boundary $4.27$ voxels too shallow, constant velocity overshoots to $+1.04$ because the fixture is decelerating, and the learned correction leaves $-0.05$ (mean of three seeds). Under twisting, constant velocity is already unbiased ($+0.08$ and $+0.17$).
Over the superficial tissue layer (Table~\ref{tab:volumetric}) the predicted 3D motion is within $0.13$--$0.17$\,mm of the true future motion in real time ($0.16$--$0.20$\,mm with iterative registration), against $0.34$--$0.77$\,mm for the delayed volume.

\begin{table}[t]
\centering
\caption{Volumetric accuracy (3D motion error, mm, and intensity RMSE)}
\label{tab:volumetric}
\footnotesize
\setlength{\tabcolsep}{3pt}
\begin{tabular}{@{}lccOOc@{}}
\toprule
Recording & Delayed & CV & Ours (It.) & Ours (RT) & Ceiling \\
\midrule
\multicolumn{6}{l}{\textit{3D motion error (mm)}} \\
\quad Chick., comp. & 0.654 & 0.217 & 0.202 & \textbf{0.170} & 0.000 \\
\quad Chick., twist & 0.340 & 0.183 & 0.176 & \textbf{0.147} & 0.000 \\
\quad Porc., comp. & 0.765 & 0.212 & 0.202 & \textbf{0.170} & 0.000 \\
\quad Porc., twist & 0.378 & 0.164 & 0.158 & \textbf{0.132} & 0.000 \\
\addlinespace
\multicolumn{6}{l}{\textit{Tissue RMSE}} \\
\quad Chick., comp. & 0.1171 & 0.1092 & \textbf{0.1057} & 0.1065 & 0.0989 \\
\quad Chick., twist & \textbf{0.1160} & 0.1289 & 0.1275 & 0.1269 & 0.1242 \\
\quad Porc., comp. & 0.1110 & 0.1096 & 0.1079 & \textbf{0.1061} & 0.1065 \\
\quad Porc., twist & \textbf{0.1213} & 0.1268 & 0.1250 & 0.1241 & 0.1252 \\
\addlinespace
\multicolumn{6}{l}{\textit{Volume RMSE}} \\
\quad Chick., comp. & 0.0844 & 0.0795 & \textbf{0.0783} & 0.0786 & 0.0736 \\
\quad Chick., twist & 0.0844 & 0.0759 & 0.0751 & \textbf{0.0746} & 0.0738 \\
\quad Porc., comp. & 0.0840 & 0.0726 & 0.0723 & \textbf{0.0711} & 0.0706 \\
\quad Porc., twist & 0.0844 & 0.0787 & \textbf{0.0776} & 0.0777 & 0.0770 \\
\bottomrule
\end{tabular}
\tablenote{Unseen test sequences ($s = 2$), mean over sequences (and over three seeds for ours). 3D motion error: mean over the tissue region of the target volume (dilated by $4$ voxels) of the distance between the predicted displacement and the motion registered to the true future volume (iterative registration, \appref{app:metrics}), in mm with the anisotropic voxel ($0.281$\,mm lateral, $0.081$\,mm axial). Tissue / volume RMSE: intensity RMSE over the voxels where the target exceeds $0.55$ / the whole volume (normalized intensity). The ceiling applies the true future motion, and its RMSE is the floor set by speckle, which changes between volumes. Best prediction per row in bold, ceiling excluded.}
\end{table}
\begin{table*}[t]
\centering
\caption{Secondary geometry (Dice and deformed-region error, voxels)}
\label{tab:secondary}
\small
\begin{tabular}{lccccccOOO}
\toprule
 & \multicolumn{3}{c}{Delayed volume} & \multicolumn{3}{c}{Constant velocity} & \multicolumn{3}{c}{Proposed (ours)} \\
\cmidrule(lr){2-4}\cmidrule(lr){5-7}\cmidrule(lr){8-10}
Recording & Dice & Deformed & Signed & Dice & Deformed & Signed & Dice & Deformed & Signed \\
\midrule
Chicken, compr. & 0.649 & 4.44 & -4.27 & 0.818 & 1.19 & +1.04 & 0.832 & 0.80 & -0.05 \\
Chicken, twist. & 0.772 & 2.60 & -1.74 & 0.916 & 0.53 & +0.08 & 0.913 & 0.59 & -0.23 \\
Porcine, compr. & 0.830 & 1.82 & +0.29 & 0.908 & 1.03 & +0.83 & 0.927 & 0.63 & +0.30 \\
Porcine, twist. & 0.797 & 1.84 & +1.23 & 0.934 & 0.50 & +0.17 & 0.936 & 0.49 & +0.15 \\
\bottomrule
\end{tabular}
\tablenote{Tissue-region Dice, mean absolute error inside the deformed region (the columns whose true surface is deeper than the 75th percentile), and the \emph{signed} error there, where a negative value means the estimate places the surface too shallow and a positive value too deep. Proposed: mean over three seeds. Shaded: proposed method (ours).}
\end{table*}

\subsection{Intensity error and boundary error}
\label{sec:image}
\begin{figure*}[!t]
\centering
\includegraphics[width=\textwidth]{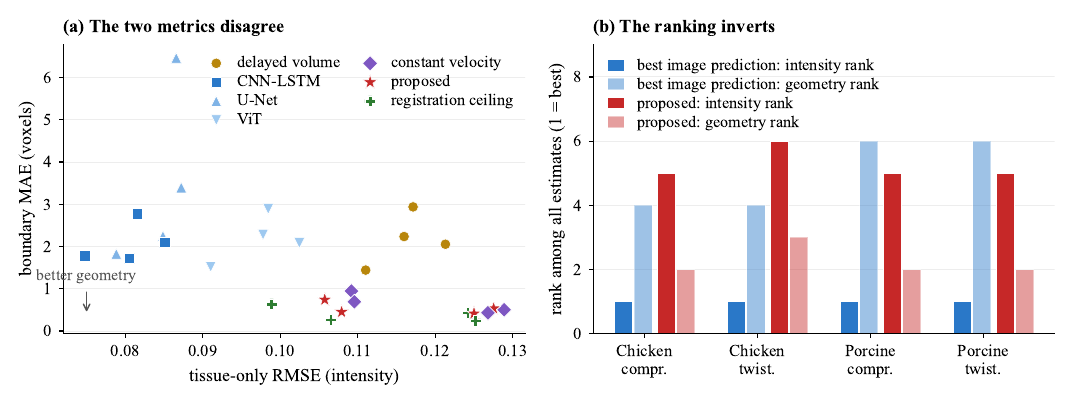}
\caption{Intensity error versus boundary error: the two metrics disagree.
(a)~Intensity error against boundary error for every estimate on all four recordings.
(b)~The rank of the best image-space network and of the proposed method (mean of three seeds) under each metric, among the seven estimates.}
\label{fig:metrics}
\end{figure*}

Scored on intensity (Table~\ref{tab:intensity}, Fig.~\ref{fig:metrics}) the end-to-end image-space networks lead on all four recordings, but scored on the boundary they trail on all four.
We then test which inputs the networks use.
With the three history volumes replaced by the last volume repeated, or with the two earlier volumes swapped (chicken compression, $128^3$), the CNN-LSTM's tissue RMSE (pooled over the test voxels) is $0.08159$ in all three cases (U-Net $0.0873$, $0.0883$ and $0.0878$, ViT $0.0985$ in all three). The networks therefore act as a learned filter of the last volume.
Because speckle changes between volumes, a blurred volume lowers voxel-wise error without moving the tissue, and on the twisting recordings the intensity metric ranks even the registration ceiling, built from the true future volume, below the delayed volume.
A volumetric prediction therefore cannot be validated on intensity error alone.

\begin{table*}[t]
\centering
\caption{Intensity error (tissue-only RMSE, normalized intensity)}
\label{tab:intensity}
\small
\begin{tabular}{lcccccOcc}
\toprule
& & \multicolumn{3}{c}{End-to-end image-space} & & & & \\
\cmidrule(lr){3-5}
Recording & Delayed & CNN-LSTM & U-Net & ViT & Const.\ vel. & Proposed (ours) & Ceiling & Ours $-$ ceiling \\
\midrule
Chicken, compr. & 0.1171 & 0.0815 & 0.0872 & 0.0984 & 0.1092 & 0.1057 $\pm$ 0.0006 & 0.0989 & +0.0069 \\
Chicken, twist. & 0.1160 & 0.0805 & 0.0848 & 0.0978 & 0.1289 & 0.1275 $\pm$ 0.0009 & 0.1242 & +0.0033 \\
Porcine, compr. & 0.1110 & 0.0747 & 0.0788 & 0.0910 & 0.1096 & 0.1079 $\pm$ 0.0021 & 0.1065 & +0.0014 \\
Porcine, twist. & 0.1213 & 0.0851 & 0.0866 & 0.1025 & 0.1268 & 0.1250 $\pm$ 0.0008 & 0.1252 & -0.0002 \\
\bottomrule
\end{tabular}
\tablenote{The same estimates scored on intensity instead of geometry (tissue-only RMSE, normalized intensity). This metric does not rank predictions of the tissue. OCT speckle changes between volumes, so a sharp volume cannot match the next volume's speckle while a blurred one lowers the RMSE without moving the tissue. Even the ceiling, the newest volume warped by the true future motion, scores worse than the image-space networks, and on twisting worse than the delayed volume. The reasonable comparisons are therefore (i) a warp-based prediction against the ceiling, the best any sharp, motion-based estimate can reach (last column, where the proposed method is within $0.007$ of it), and (ii) all methods on where the tissue is, by boundary MAE (Table~\ref{tab:accuracy}), on which the image-space networks trail on all four recordings, and by 3D motion error (Table~\ref{tab:volumetric}). No value is in bold. Shaded: proposed method (ours).}
\end{table*}

\subsection{Backbones, resolution and ablations}
\label{sec:backbones}
\begin{figure*}[!t]
\centering
\includegraphics[width=\textwidth]{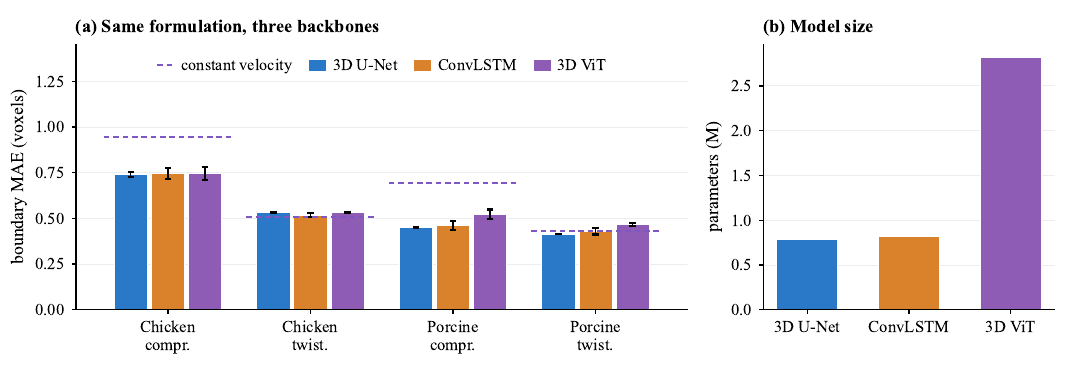}
\caption{Comparison of the three backbones.
(a)~The same formulation with three backbones, three seeds each, against constant velocity. Error bars show the standard deviation over the three seeds.
(b)~Parameter counts.}
\label{fig:backbones}
\end{figure*}

\textbf{Backbones.} A ConvLSTM or a 3D ViT in place of the 3D U-Net, with identical inputs, targets, losses and schedule, changes the boundary error by at most $0.07$ voxels despite a $3.6\times$ range in parameter count (Table~\ref{tab:backbones}, Fig.~\ref{fig:backbones}).
Every backbone stays $2.8$--$5.0\times$ closer than the delayed volume.

\textbf{Resolution.} Motion measured at $128^3$ and applied to the $256^3$ volumes (Table~\ref{tab:resolution}) roughly doubles the delayed volume's error ($1.44$--$2.94$ to $2.85$--$6.34$ voxels) but not the prediction's ($0.41$--$0.74$ to $0.66$--$1.09$).
In millimeters the prediction error falls ($0.033$--$0.060$ to $0.027$--$0.044$\,mm).

\textbf{Ablations.}  Removing the measured motion entirely (Table~\ref{tab:ablations}), prior included, is by far the largest increase in error and returns the estimate to the delayed volume or beyond ($1.51$--$3.72$ voxels).
Keeping the constant-velocity prior and removing only the network's motion inputs costs nothing ($0.39$--$0.74$ against $0.41$--$0.74$ voxels, 3D motion error within $0.012$\,mm). On these periodic stop-and-scan recordings, the correction likely draws its gain over constant velocity from the newest volume, which shows the phase of the loading, not from the motion inputs.
The measured motion therefore matters through the prior.
Of the other ablations, the global loss changes the error by at most $0.04$ voxels.
Removing the motion term slightly lowers the boundary error ($0.38$--$0.71$ against $0.41$--$0.74$) and leaves the 3D motion error within $0.009$\,mm.
We keep it so that the predicted field is trained toward the registered motion and not only toward a matching boundary, at a cost of at most $0.06$ voxels.

\begin{table*}[t]
\centering
\caption{Backbone comparison (boundary MAE, voxels)}
\label{tab:backbones}
\small
\begin{tabular}{lOOOcc}
\toprule
 & \multicolumn{3}{c}{Proposed formulation (ours)} & & \\
\cmidrule(lr){2-4}
Recording & 3D U-Net & ConvLSTM & 3D ViT & Const.\ vel. & Delayed \\
\midrule
Chicken, compr. & \textbf{0.74} $\pm$ 0.01 & 0.75 $\pm$ 0.03 & 0.75 $\pm$ 0.03 & 0.95 & 2.94 \\
Chicken, twist. & 0.53 $\pm$ 0.00 & 0.52 $\pm$ 0.01 & 0.53 $\pm$ 0.00 & \textbf{0.51} & 2.24 \\
Porcine, compr. & \textbf{0.45} $\pm$ 0.00 & 0.46 $\pm$ 0.02 & 0.52 $\pm$ 0.03 & 0.69 & 1.44 \\
Porcine, twist. & \textbf{0.41} $\pm$ 0.00 & 0.43 $\pm$ 0.02 & 0.47 $\pm$ 0.01 & 0.43 & 2.06 \\
\midrule
Parameters & 0.79\,M & 0.82\,M & 2.82\,M & --- & --- \\
\bottomrule
\end{tabular}
\tablenote{Boundary MAE in voxels, mean $\pm$ standard deviation over three seeds, with identical inputs, targets, losses and schedule. Shaded: ours.}
\end{table*}

\begin{table}[t]
\centering
\caption{Resolution transfer (boundary MAE, voxels)}
\label{tab:resolution}
\footnotesize
\setlength{\tabcolsep}{3pt}
\begin{tabular}{@{}lcOccOc@{}}
\toprule
 & \multicolumn{3}{c}{$128^3$ grid} & \multicolumn{3}{c}{$256^3$ grid} \\
\cmidrule(lr){2-4}\cmidrule(lr){5-7}
Recording & Dly. & Prop. & $\times$ & Dly. & Prop. & $\times$ \\
\midrule
Chick., comp. & 2.94 & 0.74 & 4.0 & 6.34 & 1.09 & 5.8 \\
Chick., twist & 2.24 & 0.53 & 4.2 & 4.76 & 0.83 & 5.8 \\
Porc., comp. & 1.44 & 0.45 & 3.2 & 2.85 & 0.75 & 3.8 \\
Porc., twist & 2.06 & 0.41 & 5.0 & 4.14 & 0.66 & 6.2 \\
\bottomrule
\end{tabular}
\tablenote{Motion is measured by registration on the $128^3$ grid and the resulting field is applied on the grid shown, so the $256^3$ half of the table costs no extra registration. Delayed (Dly.) and proposed (Prop.) boundary MAE in voxels of the respective grid, and $\times$ is their ratio. In millimeters (axial voxel 0.081\,mm at $128^3$, 0.040\,mm at $256^3$) the proposed error is 0.033--0.060\,mm at $128^3$ and 0.027--0.044\,mm at $256^3$, lower at $256^3$ on every recording. The voxel columns are not comparable across grids.}
\end{table}
\begin{table*}[t]
\centering
\caption{Ablation studies (boundary MAE, voxels / 3D motion error, mm)}
\label{tab:ablations}
\small
\begin{tabular}{lcOcccc}
\toprule
Recording & Const.\ vel. & Proposed (ours) & Global loss & No motion input & No motion input, prior kept & No motion term \\
\midrule
Chicken, compr. & 0.95\,/\,0.217 & 0.74\,/\,0.202 & 0.74 & 3.72\,/\,0.745 & 0.74\,/\,\textbf{0.190} & \textbf{0.71}\,/\,0.193 \\
Chicken, twist. & 0.51\,/\,0.183 & 0.53\,/\,\textbf{0.176} & 0.54 & 2.98\,/\,0.348 & 0.50\,/\,0.181 & \textbf{0.48}\,/\,0.184 \\
Porcine, compr. & 0.69\,/\,0.212 & 0.45\,/\,0.202 & 0.49 & 1.51\,/\,0.801 & \textbf{0.41}\,/\,\textbf{0.200} & 0.43\,/\,0.202 \\
Porcine, twist. & 0.43\,/\,0.164 & 0.41\,/\,\textbf{0.158} & 0.43 & 2.38\,/\,0.482 & 0.39\,/\,0.162 & \textbf{0.38}\,/\,0.161 \\
\bottomrule
\end{tabular}
\tablenote{Unseen test period, mean over seeds $0$--$2$ (standard deviation $\le 0.014$ voxels and $\le 0.012$\,mm,
except no motion input: $0.07$--$0.87$ voxels, $\le 0.08$\,mm). Constant velocity has no seed. No motion input: $D_1, D_0$ removed
from the network and from the prior. Prior kept: removed from the network input only. 3D motion error as in
\appref{app:metrics}, not evaluated for the global loss. Best per row and metric in bold, constant velocity included.
Shaded: ours.}
\end{table*}

\subsection{Cross-specimen transfer}
\label{sec:transfer}
\begin{figure*}[!t]
\centering
\includegraphics[width=\textwidth]{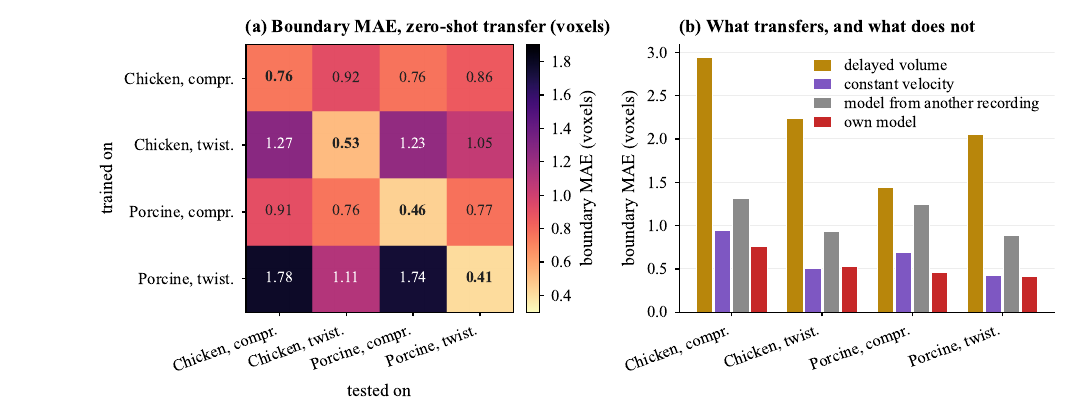}
\caption{Zero-shot cross-recording transfer.
(a)~Boundary MAE for every train/test pair.
(b)~What transfers (registration, via constant velocity) against what does not (the learned correction). The gray bar is the mean of the three models trained on the other recordings.}
\label{fig:transfer}
\end{figure*}

Applied to another recording without adaptation, a prediction network roughly doubles its boundary error and is worse than constant velocity in $11$ of $12$ train/test pairs (Table~\ref{tab:transfer}, Fig.~\ref{fig:transfer}). The measured motion transfers by construction, but the learned correction does not, so a model is fitted per specimen.
The learned registration behaves the same way. Trained on the other three recordings, its fields are $1.4$--$3.1$ voxels from the iterative ones and the prediction on them errs by $0.97$--$1.78$ voxels (against $0.41$--$0.74$), while trained on the recording's own first two periods its fields differ by $0.6$--$0.8$ voxels at $s = 2$.

\begin{table*}[t]
\centering
\caption{Cross-recording transfer (boundary MAE, voxels)}
\label{tab:transfer}
\small
\begin{tabular}{lcccc}
\toprule
Trained on & \multicolumn{4}{c}{Tested on} \\
\cmidrule(lr){2-5}
 & Chicken, compr. & Chicken, twist. & Porcine, compr. & Porcine, twist. \\
\midrule
Chicken, compr. & \textbf{0.76} & 0.92 & 0.76 & 0.86 \\
Chicken, twist. & 1.27 & \textbf{0.53} & 1.23 & 1.05 \\
Porcine, compr. & 0.91 & 0.76 & \textbf{0.46} & 0.77 \\
Porcine, twist. & 1.78 & 1.11 & 1.74 & \textbf{0.41} \\
\midrule
Constant velocity & 0.95 & 0.51 & 0.69 & 0.43 \\
Delayed volume & 2.94 & 2.24 & 1.44 & 2.06 \\
\bottomrule
\end{tabular}
\tablenote{Boundary MAE in voxels when a prediction network trained on one recording is applied, without adaptation, to the unseen test frames of another. Diagonal entries are the standard result (seed 0, so they differ from the three-seed means of Table~\ref{tab:accuracy} by up to $0.02$). A transferred model is worse than constant velocity in 11 of 12 pairs.}
\end{table*}

\subsection{Real-time pipeline at a 4\,s delay}
\label{app:realtime-4s}
With the history interval and the delay doubled to $s = \Delta = 4$\,s ($8$ unseen test sequences per recording), the real-time pipeline has a lower error than the iterative one on three of four recordings, significantly on both compression recordings ($p = 0.016$), and is $0.02$ voxels higher on chicken twisting (Table~\ref{tab:realtime-4s}).
Both remain $2.5$--$4.6\times$ closer to the truth than the delayed volume.

\begin{table}[t]
\centering
\caption{Real-time prediction at a 4\,s delay (boundary MAE, voxels)}
\label{tab:realtime-4s}
\small
\setlength{\tabcolsep}{3pt}
\begin{tabular}{lccOc}
\toprule
Recording & Delayed & Iter. & Real time & $p$ \\
\midrule
Chick., comp. & 4.53 & 1.21 & \textbf{1.10} & 0.016 \\
Chick., twist & 3.93 & \textbf{0.90} & 0.92 & 0.547 \\
Porc., comp. & 2.40 & 0.97 & \textbf{0.84} & 0.016 \\
Porc., twist & 4.01 & 0.98 & \textbf{0.88} & 0.104 \\
\bottomrule
\end{tabular}
\tablenote{Stop-and-scan, history interval and delay $s = \Delta = 4$\,s, 8 unseen test sequences per recording (frames $80$--$99$). Otherwise as Table~\ref{tab:accuracy}. Mean over three seeds, lower of the two pipelines in bold. $p$: iterative against real time, exact Wilcoxon signed-rank test on the per-sequence errors, Benjamini--Hochberg over the four recordings. Shaded: proposed method (ours).}
\end{table}

\subsection{Computation time}
\label{app:timing}
Table~\ref{tab:timing} splits the time per new volume of Table~\ref{tab:accuracy} into registration, network and warp.
The iterative registration takes $714$ of the $717$\,ms of the iterative pipeline, and the learned registration replaces it with $1.0$\,ms.

\begin{table}[t]
\centering
\caption{Computation time per new volume (ms)}
\label{tab:timing}
\footnotesize
\setlength{\tabcolsep}{3pt}
\begin{tabular}{lrrrr}
\toprule
Method & Registr. & Network & Warp & Total \\
\midrule
Delayed & --- & --- & 1.0 & 1.0 \\
CV / damped CV & 714 & 0.1 & 1.4 & 716 \\
Surf.\ Kalman & --- & 2.8 & --- & 2.8 \\
CNN-LSTM & --- & 45.6 & 1.0 & 46.6 \\
U-Net & --- & 40.8 & 1.0 & 41.9 \\
ViT & --- & 25.8 & 1.0 & 26.8 \\
Proposed (U-Net) & 714 & 1.6 & 1.4 & 717 \\
Prop., ConvLSTM & 714 & 1.8 & 1.4 & 717 \\
Prop., ViT & 714 & 1.8 & 1.4 & 717 \\
\midrule
\rowcolor{gray!13}Prop., real-time (ours) & 1.0 & 1.1 & 1.0 & 3.2 \\
\bottomrule
\end{tabular}
\tablenote{
Time per new volume on the critical path (RTX 5080, volumes already on the GPU), median over the $14$ test frames, mean over the four \emph{ex vivo} recordings.
Registration covers only the newest volume pair, because the older field was computed for the previous volume.
Warp includes the tissue-region extraction for the planner. The end-to-end networks warp inside their own forward pass, so their Warp column is the extraction only.
MPPI adds $1.9$\,ms per update, $10$ updates per volume (up to $3.3$\,ms with the scoring of a full simulated trial).
Real-time: learned instead of iterative registration, timed in a separate benchmark (eight stop-and-scan recordings, five runs each, $90\,\%$ of the runs within $3.1$--$3.5$\,ms), $0.7\,\%$ of the $471$\,ms raster.
Timing varies between benchmarks, so the same network architecture takes $1.1$\,ms here and $1.6$\,ms in the Proposed (U-Net) row.
In continuous mode, the iterative path takes $702$\,ms, longer than the raster.
Shaded: proposed method (ours).
}
\end{table}

\subsection{Rigid versus non-rigid representation}
\label{sec:rigid}
Even given the true future motion (Table~\ref{tab:rigid}), one translation of the whole tissue is worse than no motion on both twisting recordings and at most $12\,\%$ better on compression, and one per $32^3$ region (the region size of~\cite{bengs2020forecasting}) is still worse than the proposed prediction in seven of eight conditions.
Only with $512$ translations of $16^3$ regions does the best rigid fit reach the prediction at the boundary.
Cut that finely, a rigid representation is a coarse non-rigid field.

\begin{table*}[t]
\centering
\caption{Rigid representation against the proposed prediction (boundary MAE, voxels)}
\label{tab:rigid}
\small
\setlength{\tabcolsep}{4pt}
\begin{tabular}{lcccccOcc}
\toprule
 & & & \multicolumn{3}{c}{Best rigid fit} & & & \\
\cmidrule(lr){4-6}
Recording & $s$ & None & 1 vector & $32^3$ & $16^3$ & Ours & Non-rigid & Deep \\
\midrule
Chick., comp. & 2 & 2.94 & 2.58 & 0.84 & 0.71 & 0.74 & 0.63 & 2.09 / 0.78 \\
Chick., twist & 2 & 2.24 & 2.45 & 0.87 & 0.57 & 0.53 & 0.43 & 0.68 / 0.40 \\
Porc., comp. & 2 & 1.44 & 1.28 & 0.57 & 0.44 & 0.45 & 0.26 & 1.20 / 0.74 \\
Porc., twist & 2 & 2.06 & 2.33 & 0.89 & 0.51 & 0.41 & 0.25 & 3.04 / 0.91 \\
\addlinespace
Chick., comp. & 4 & 4.53 & 4.42 & 1.13 & 0.99 & 1.21 & 0.72 & 3.96 / 1.16 \\
Chick., twist & 4 & 3.93 & 4.01 & 1.55 & 0.97 & 0.90 & 0.60 & 1.25 / 0.56 \\
Porc., comp. & 4 & 2.40 & 2.30 & 1.08 & 0.78 & 0.97 & 0.33 & 2.19 / 0.89 \\
Porc., twist & 4 & 4.01 & 4.46 & 1.80 & 1.06 & 0.98 & 0.44 & 4.96 / 1.68 \\
\bottomrule
\end{tabular}
\tablenote{Boundary MAE in voxels on the unseen test sequences. None: the delayed volume. Best rigid fits: the least-squares translation of the true future motion (iterative registration of the true future volume) over the tissue, one vector for the whole tissue or one per cubic region of the given side, so they know the future. A single-vector predictor of a region~\cite{bengs2020forecasting} cannot do better than its best rigid fit. Proposed: iterative pipeline, mean over three seeds, no knowledge of the future. Non-rigid: the true future motion itself. Deep: displacement error (voxels) at least $30$ voxels below the surface, one-vector fit / proposed. The $32^3$ and $16^3$ fits are lower than the one-vector fit there. Shaded: proposed method (ours).}
\end{table*}

\subsection{Continuous acquisition}
\label{sec:continuous-app}
\begin{figure*}[!t]
\centering
\includegraphics[width=\textwidth]{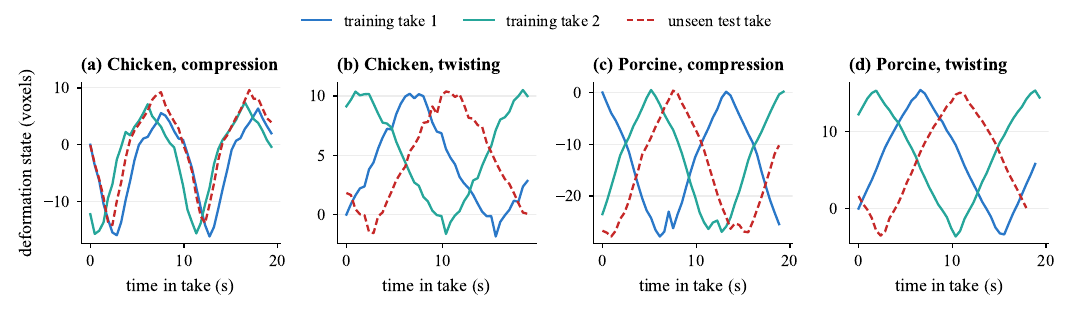}
\caption{Deformation states in continuous acquisition (\emph{ex vivo}).
Deformation state of every volume over time for the two training takes and the unseen test take.
In total, $98$--$100\,\%$ of the test volumes lie within one frame-to-frame step of a training state.}
\label{fig:continuous-states}
\end{figure*}

Each condition was recorded as three takes of about $20$\,s started at different points of the loading.
Dropping the incomplete first and last volume leaves $39$--$42$ volumes per take, and the loading period is $10$--$17$\,s.
Normalization and the region threshold are fitted on the training takes only.
Because the random sequences of a take share target volumes, the statistics treat each unseen test volume as one unit (Table~\ref{tab:continuous-stats}). The improvement is significant against every baseline on every condition, and the prediction is lower on $70$--$97\,\%$ of the test volumes.
The test take revisits deformation states seen in training at new timing (Fig.~\ref{fig:continuous-states}), so this study tests new timing, not new deformation.
\appref{app:phantoms} reports the continuous phantom recordings.

\begin{table}[t]
\centering
\caption{Paired improvement in continuous acquisition (voxels)}
\label{tab:continuous-stats}
\small
\setlength{\tabcolsep}{3pt}
\begin{tabular}{lccc}
\toprule
Comparison & Improvement [95\,\% CI] & Improved (\%) & $p$ \\
\midrule
\multicolumn{4}{l}{\textit{Chicken, compr.}, $n=36$} \\
\quad vs Delayed & 3.87 [2.93, 5.87] & 83 & $<$0.001 \\
\quad vs CV & 2.77 [1.59, 3.92] & 89 & $<$0.001 \\
\quad vs Damped CV & 2.23 [0.89, 3.54] & 83 & $<$0.001 \\
\midrule
\multicolumn{4}{l}{\textit{Chicken, twist.}, $n=35$} \\
\quad vs Delayed & 1.56 [1.23, 2.04] & 91 & $<$0.001 \\
\quad vs CV & 0.50 [0.21, 0.82] & 80 & $<$0.001 \\
\quad vs Damped CV & 0.50 [0.21, 0.83] & 80 & $<$0.001 \\
\midrule
\multicolumn{4}{l}{\textit{Porcine, compr.}, $n=35$} \\
\quad vs Delayed & 4.47 [3.16, 5.39] & 97 & $<$0.001 \\
\quad vs CV & 1.51 [0.82, 2.44] & 86 & $<$0.001 \\
\quad vs Damped CV & 1.60 [0.68, 2.50] & 80 & $<$0.001 \\
\midrule
\multicolumn{4}{l}{\textit{Porcine, twist.}, $n=33$} \\
\quad vs Delayed & 1.82 [1.39, 2.38] & 94 & $<$0.001 \\
\quad vs CV & 0.54 [0.04, 0.85] & 70 & 0.006 \\
\quad vs Damped CV & 0.54 [0.03, 0.85] & 70 & 0.006 \\
\bottomrule
\end{tabular}
\tablenote{Paired improvement of the proposed prediction over each baseline in continuous acquisition (\emph{ex vivo}). The randomly timed sequences of an unseen test take share target volumes, so the unit of analysis is the target volume ($n$ per recording, its sequences averaged). Improvement: baseline minus proposed boundary MAE (voxels), mean with 95\,\% moving-block bootstrap interval (blocks of 8 consecutive volumes, 2000 resamples). Improved: share of volumes on which the proposed prediction is lower. $p$: exact paired Wilcoxon signed-rank test per volume, Benjamini--Hochberg adjusted (12 comparisons).}
\end{table}

\section{Prediction on Silicone Phantoms}
\label{app:phantoms}
\begin{figure*}[!t]
\centering
\includegraphics[width=\textwidth]{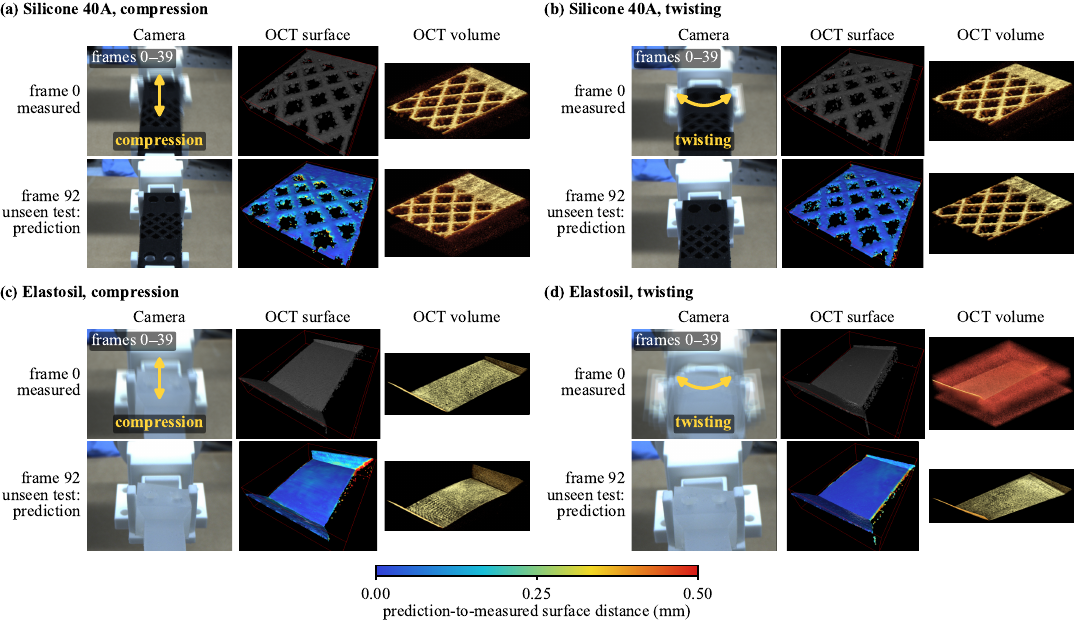}
\caption{Phantom specimens, loading and predicted surfaces, shown as in Fig.~\ref{fig:studies-exvivo}. (a)--(d)~Silicone~40A and Elastosil under compression and twisting, at frame~$0$ (measured) and at unseen test frame~$92$ (prediction, colored by its distance to the measured surface).}
\label{fig:studies-phantom}
\end{figure*}

The accuracy evaluation was repeated on four silicone phantom recordings (Fig.~\ref{fig:studies-phantom}, Table~\ref{tab:accuracy}) with the same protocol.
Only the region threshold differs, because silicone is low-contrast in OCT and at $k = 5$ the tissue is detected over only $30$--$49\,\%$ of the lateral field.
We choose $k$ per recording as the largest value of the ladder $k \in \{5, 4, 3, 2.5\}$ in \appref{app:layer} that detects at least half of the field on average over seven frames sampled evenly from frames $0$--$79$ (the frames used for training and model selection).
The same rule returns $k = 5$ on all four \emph{ex vivo} stop-and-scan recordings ($52$--$64\,\%$ coverage at $k = 5$ in the same frames).
In continuous acquisition it gives $k = 4$ on chicken compression and $k = 5$ on the other three \emph{ex vivo} recordings.
The image-space networks are one trained model each.

\begin{figure*}[t]
\centering
\includegraphics[width=\textwidth]{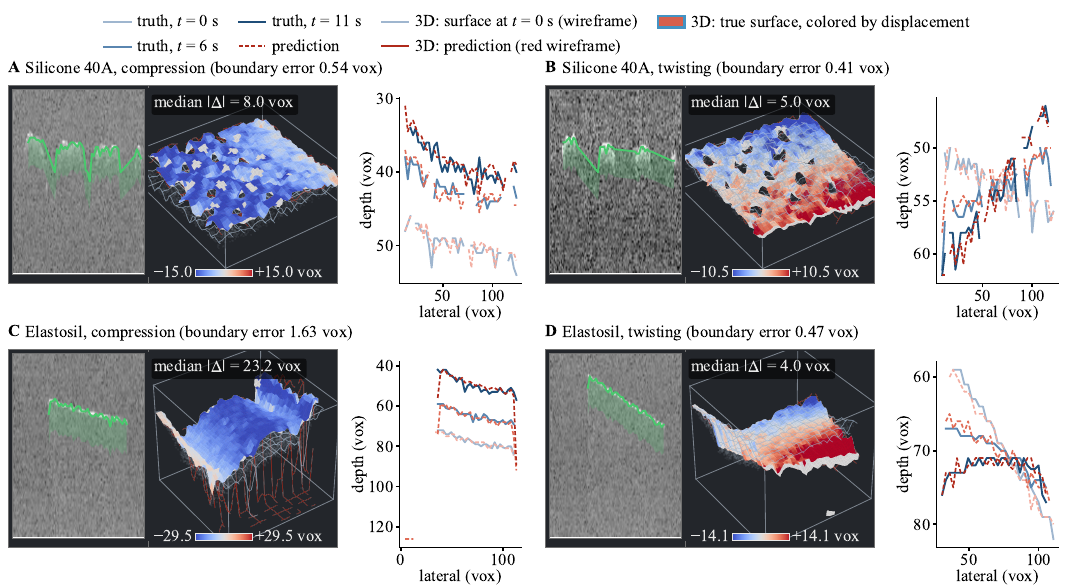}
\caption{Intrinsic deformation and its prediction on the four phantom recordings (A)--(D), shown as in Fig.~\ref{fig:deformation}. Left: B-scan with the inferred boundary (green line) and the tissue region beneath it (green shading). Middle: surface at the last unseen test frame, colored by displacement since the first frame, with the prediction as a red wireframe. Right: surface profiles at three unseen test frames, truth solid and prediction dashed. In C, the red wireframe drops toward the bottom of the box because the tissue region of the predicted volume includes voxels near the bottom of the volume, where the true volume has almost none.}
\label{fig:deformation-phantom}
\end{figure*}

Every motion-compensated estimate removes most of the delay error. The delayed volume errs by $1.07$--$3.76$ voxels and the proposed prediction with iterative registration by $0.38$--$1.64$, $2.3$--$4.0$ times less ($p < 0.001$ on each recording).
Unlike the \emph{ex vivo} compression recordings, the learned correction of the iterative pipeline adds nothing measurable over constant velocity on any phantom ($p \ge 0.44$), and two baselines are lower on one recording each, damped constant velocity on Silicone~40A twisting ($0.36$ against $0.38$, $p = 0.017$) and the surface Kalman filter on Elastosil compression ($1.28$ against $1.64$, $p = 0.036$).
The real-time pipeline has a lower error than the iterative one on all four phantoms, significantly on three ($p \le 0.009$, exact Wilcoxon test, Benjamini--Hochberg over the four phantoms), and the lowest error of all methods on three of them, $2.8$--$4.4$ times below the delayed volume.
On Elastosil compression the surface Kalman filter ($1.28$) and one trained CNN-LSTM ($1.18$) are lower than the real-time prediction ($1.34$), but the CNN-LSTM error ranges from $1.18$ to $6.30$ over three training seeds and is not significantly lower ($p = 0.12$).
Fig.~\ref{fig:deformation-phantom} shows the deformation and its prediction on the phantoms.

In continuous acquisition, with the protocol of Table~\ref{tab:accuracy}, the prediction has the lowest error on three of the four phantom recordings (Table~\ref{tab:continuous-phantom}).
On these three, it is lower than the delayed volume ($p < 0.001$), but lower than both constant-velocity baselines only on Silicone~40A twisting.
On Elastosil twisting even registration to the true future volume is worse than the delayed volume ($2.54$ against $2.28$ voxels). Registration does not follow the motion of this recording, so the prediction built on it is also worse ($2.74$).

\begin{table}[t]
\centering
\caption{Continuous acquisition, phantoms (boundary MAE, voxels)}
\label{tab:continuous-phantom}
\small
\setlength{\tabcolsep}{2.5pt}
\begin{tabular}{lcccOc}
\toprule
Recording & Delayed & CV & Damped & Ours & Ceiling \\
\midrule
Silicone 40A, compr. & 2.29 & 2.33 & 1.63 & \textbf{1.52}\,$\pm$\,0.19 & 0.22 \\
Silicone 40A, twist. & 3.18 & 1.76 & 1.54 & \textbf{0.85}\,$\pm$\,0.02 & 0.23 \\
Elastosil, compr. & 3.04 & 2.36 & 2.28 & \textbf{2.20}\,$\pm$\,0.13 & 0.90 \\
Elastosil, twist. & \textbf{2.28} & 2.81 & \textbf{2.28} & 2.74\,$\pm$\,0.03 & 2.54 \\
\bottomrule
\end{tabular}
\tablenote{Boundary MAE in voxels pooled over 101--104 randomly timed test sequences per recording, with the protocol and columns of Table~\ref{tab:accuracy}. Proposed: mean over three seeds $\pm$ the standard deviation of the seed means. Lower is better. The lowest error in each row is in bold (ceiling excluded). Per unseen test volume ($n = 35$--$36$, exact Wilcoxon signed-rank test, Benjamini--Hochberg over the 12 comparisons), the prediction is lower than the delayed volume on the first three recordings ($p < 0.001$) and lower than both constant-velocity baselines only on Silicone~40A twisting ($p < 0.001$) and lower than constant velocity on Silicone~40A compression ($p < 0.001$). On Elastosil twisting the ceiling, registration to the true future volume, is already worse than the delayed volume, and the prediction is worse than the delayed volume ($p < 0.001$). Shaded: proposed method (ours).}
\end{table}

\begin{table}[t]
\centering
\caption{Simulated planning on the silicone phantoms (success rate, \%)}
\label{tab:phantom-planning}
\footnotesize
\setlength{\tabcolsep}{3pt}
\begin{tabular}{lcccOc}
\toprule
Recording & Delayed & Surf.-only & Const.\ vel. & Ours & True \\
\midrule
\multicolumn{6}{l}{\textit{Approach and hold}} \\
Silicone 40A, compr. & 30 & --- & \textbf{100} & \textbf{100} & 90 \\
Silicone 40A, twist. & 95 & --- & \textbf{100} & \textbf{100} & 100 \\
Elastosil, compr. & 0 & --- & 25 & \textbf{40} & 100 \\
Elastosil, twist. & \textbf{100} & --- & \textbf{100} & \textbf{100} & 100 \\
\addlinespace
\multicolumn{6}{l}{\textit{Standoff scan}} \\
Silicone 40A, compr. & 55 & --- & \textbf{100} & \textbf{100} & 100 \\
Silicone 40A, twist. & n/a & n/a & n/a & n/a & n/a \\
Elastosil, compr. & 0 & --- & \textbf{95} & \textbf{95} & 100 \\
Elastosil, twist. & 95 & --- & \textbf{100} & \textbf{100} & 100 \\
\addlinespace
\multicolumn{6}{l}{\textit{Subsurface}} \\
Silicone 40A, compr. & 5 & 0 & \textbf{65} & \textbf{65} & 100 \\
Silicone 40A, twist. & 30 & 15 & \textbf{60} & 50 & 100 \\
Elastosil, compr. & \textbf{15} & 10 & 10 & \textbf{15} & 95 \\
Elastosil, twist. & \textbf{0} & \textbf{0} & \textbf{0} & \textbf{0} & 65 \\
\bottomrule
\end{tabular}
\tablenote{Planning on the silicone phantoms, success rate (\%) over $20$ seeds per condition, with the controller, tasks and definitions of Table~\ref{tab:planning} and the region threshold and prediction network of Table~\ref{tab:accuracy}. Surf.-only is a belief only in the subsurface task. True: planning on the true tissue. n/a: no lateral row is detected over $60\,\%$ of its length, so the scan task cannot be posed on that recording. Shaded: proposed method (ours).}
\end{table}

\section{Motion-Planning Benchmark}
\label{app:planning}
\begin{table}[t]
\centering
\caption{Surface-marker tracking (errors in voxels)}
\label{tab:markers}
\footnotesize
\setlength{\tabcolsep}{4pt}
\begin{tabular}{@{}lcccc@{}}
\toprule
Belief & Marker & Hold & Succ.\ (\%) & $p$ \\
\midrule
Delayed volume & 0.92 & 1.62 & 100 & --- \\
Surface-only & 0.92 & 1.62 & 100 & --- \\
Constant velocity & 0.67 & 1.31 & 100 & $<$0.001 \\
Proposed prediction & 0.74 & 1.41 & 100 & 0.001 \\
True markers (detected) & 0.00 & 1.15 & 100 & --- \\
\bottomrule
\end{tabular}
\tablenote{Surface-marker tracking on the three-marker phantom, unseen test frames, 20 seeds. Marker: mean distance from the believed to the detected marker (voxels). Hold: tip-to-target RMSE over the second half (voxels). $p$: Wilcoxon signed-rank test on hold error against the delayed volume (exact, Benjamini--Hochberg over the two estimates). Surface-only is identical to the delayed volume on this phantom.}
\end{table}

\subsection{MPPI controller and tasks}
The planner is MPPI control of a point agent (double integrator). At each update, $K = 512$ rollouts of horizon $H = 20$, step $\mathrm{d}t = 0.1$ frames, are combined with temperature $\lambda = 1.0$.
For a rollout point at lateral position $(x,y)$ and depth $z$ the obstacle cost is
\begin{equation}
c(x,y,z) = \bigl[\max\bigl(0,\; \rho - (\mathcal{S}_b(x,y) - z)\bigr)\bigr]^2 ,
\end{equation}
with $\mathcal{S}_b$ the believed surface and safety radius $\rho = 3.0$ voxels.
The standoff target is $6.0$ voxels above the surface, and a collision is recorded when the agent is at or below the \emph{true} surface.
Each update runs as a few batched PyTorch operations on one GPU (RTX~5080). All perturbations are drawn at once, all rollouts are integrated in parallel, the cost of all $10{,}240$ rollout points is read from the believed height field in one indexed lookup, and the shifted control sequence warm-starts the next update.
One update takes $1.9$\,ms.
The planner updates every $0.1$ frame, on volumes interpolated linearly between the recorded ones.

The belief sources are the delayed volume, the CNN-LSTM prediction, constant velocity, the proposed prediction (iterative and real-time) and planning on the true current tissue.
Each condition uses $20$ seeds.
A seed fixes the start and the sampling noise, so conditions are paired.
A trial of the two surface tasks succeeds if the tool never collides and, in approach-and-hold, stays within $3$ voxels of the goal in at least $80\,\%$ of the steps of the second half. In the standoff scan, the RMSE of its standoff error from step $10$ on must be below $3$ voxels.
A fourth task (traverse) did not separate the beliefs and is not reported.

\subsection{Subsurface task}
\label{app:subsurface}
\begin{figure*}[!t]
\centering
\includegraphics[width=\textwidth]{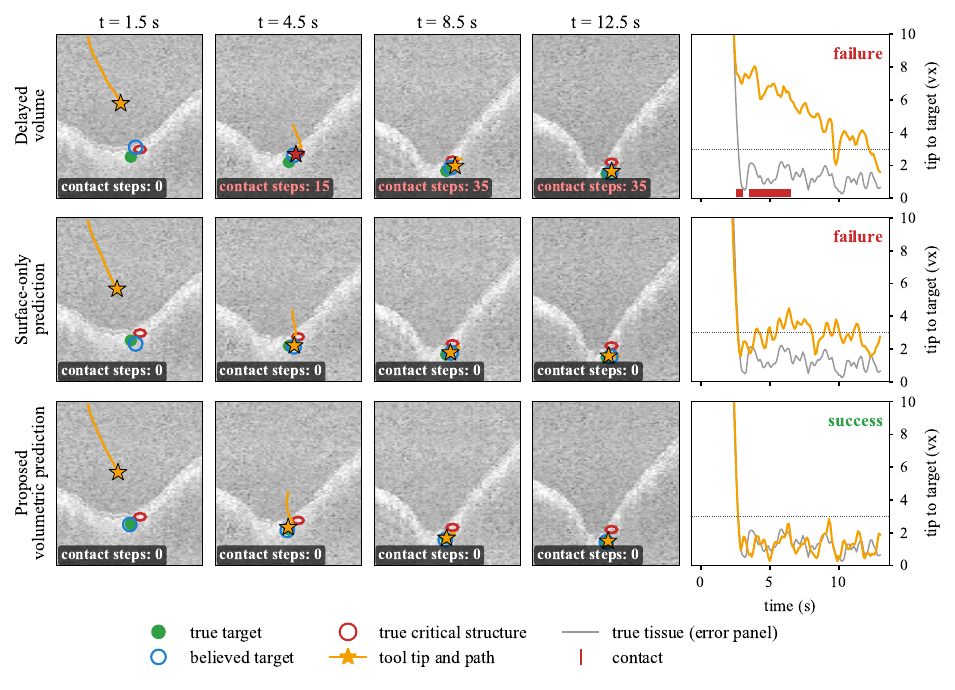}
\caption{Subsurface planning under three beliefs.
One subsurface trial (chicken, compression) run three times from the same seed, differing only in what the planner believes.
Each B-scan is the depth slice of the \emph{true} volume through the true target at that moment, with the true target (filled), the believed target (hollow), the true structure (red), and the tool tip with its recent path.
Right: distance from the tip to the true target, with the true tissue in gray and contact with the structure marked in red, and the dotted line at the $3$-voxel success distance (\appref{app:subsurface}).
Table~\ref{tab:planning} gives the rates over all seeds.}
\label{fig:subsurface}
\end{figure*}

In the subsurface task, the obstacle cost becomes $\bigl[\max(0,\; \rho_s - \lVert p - c_b \rVert)\bigr]^2$ around the believed structure center $c_b$, $\rho_s = 4.0$ voxels, and the target cost is the squared distance to the believed target.
Each trial places the target $6$ voxels below the surface of a column detected in the first and last frame, and the structure $6$ voxels from it in a random direction.
The tool starts $25$ voxels to the side.
A trial succeeds if the tip never comes within $2.5$ voxels of the true structure and stays within $3$ voxels of the true target for at least $80\,\%$ of the second half.
True positions are carried through the registrations of consecutive frames (chained registration, $0.7$--$0.9$ voxels from the direct one).
With these true positions, planning on the true tissue succeeds on every trial.
The trials use seeds $100$--$119$, and the settings were checked on separate tuning seeds only.
Fig.~\ref{fig:subsurface} shows one trial.

\subsection{Long-horizon planning on time-varying predicted volumes}
\label{app:long-horizon}
Because a predicted volume costs about $3$\,ms, the planner can check each rollout step against the surface predicted for its own time instead of one fixed surface. It uses predictions $0$--$4$\,s ahead in $0.5$\,s steps (horizons $2$--$6$\,s, inside the trained range), which take about $20$\,ms per volume.
Training paired each horizon with an equal history interval, so these horizons with $s = 2$, and the half-second steps, were not seen in training.
On a stress task, holding $3$ voxels above a column whose true surface rises by more than $6$ voxels within $4$\,s (both compression recordings, every belief computed three times from the start $\times$ $20$ seeds), collisions on chicken compression fell from $26.7\,\%$ (static, $2$\,s) to $5.0\,\%$ (time-varying, $4$\,s; fewer collisions on $8$ of the $20$ seeds and more on none, $p = 0.008$), success rose from $66.7$ to $83.3\,\%$, and with the real-time predictor collisions fell from $15.0$ to $0\,\%$ (collisions in $3$ and $0$ of $20$ seeds, $p = 0.25$).
A longer horizon on a static surface gave no gain.
On porcine compression the time-varying belief did not help (collisions $0$ to $6.7\,\%$, stress task pooled over both recordings, seed-level sign test, $p = 0.23$).
On the standard tasks it did not help with iterative registration.
With the real-time predictor it lowered collisions on approach-and-hold on chicken compression from $30$ to $15\,\%$ (collisions in $6$ and $3$ of $20$ seeds, McNemar $p = 0.25$, not significant). The real-time predictor is computed once, so its outcome is the same in all three.
Long-horizon prediction pays where the tissue moves toward the tool faster than a static belief can absorb.
The planner weights were not retuned for the longer horizon.

\subsection{Planning on silicone phantoms}
\label{app:phantom-planning}
\begin{figure*}[t]
\centering
\includegraphics[width=\textwidth]{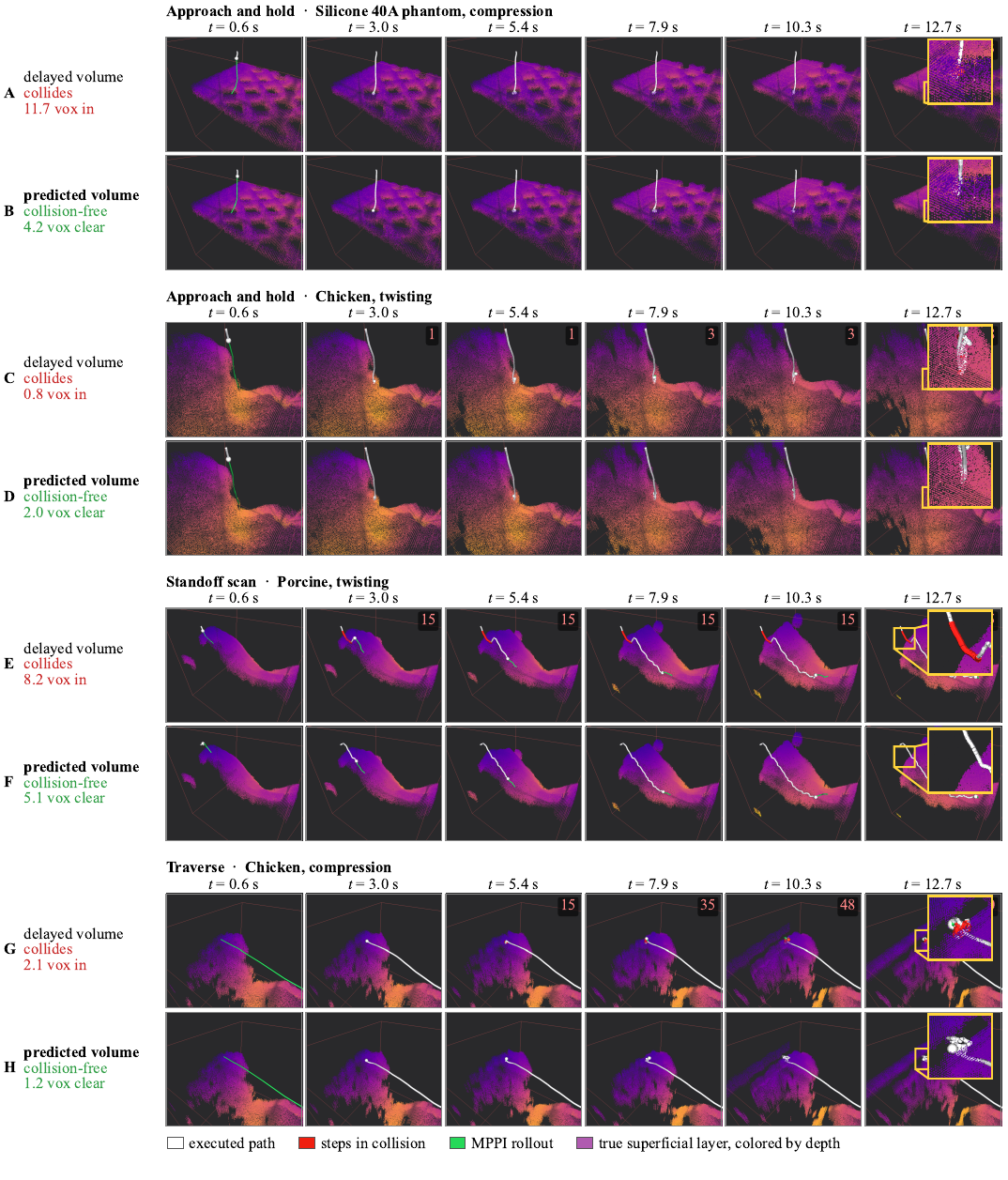}
\caption{Planning across specimens and tasks.
Four trials, each shown twice, planned on the delayed volume (upper row) and on the proposed prediction (lower row), with the task, the seed, the true tissue and the sampling noise held fixed, so the rows differ only in what the planner believed.
Columns are moments through the trial.
The true superficial layer at that moment is colored by depth, white the executed path, red the steps that entered the tissue, green the rollout being executed.
The badge counts planner steps in collision so far.
The delayed rows collide at different points, early on the two twisting recordings (C, E), mid-trial on chicken compression (G) and only at the end of the hold on the phantom (A), wherever the tissue has moved away from the volume the planner is holding.
In the last column, local views magnify the same region (yellow box) in both runs of a trial, where the delayed run collided.
The phantom trial is from the phantom planning benchmark of Table~\ref{tab:phantom-planning}. G and H show the traverse task, which is not in the tables (\appref{app:planning}).}
\label{fig:planning-tasks}
\end{figure*}

The surface and subsurface benchmarks were run unchanged on the four phantoms (Table~\ref{tab:phantom-planning}).
Where the phantom moves enough for the delayed volume to fail, any motion-compensated belief recovers most of the loss. On the compression recordings, approach-and-hold rises from $30$ to $100\,\%$ (Silicone~40A) and from $0$ to $25$--$40\,\%$ (Elastosil), the standoff scan from $55$ to $100\,\%$ and from $0$ to $95\,\%$.
Under twisting the delayed volume already succeeds on $95$--$100\,\%$ of seeds.
The subsurface result repeats on Silicone~40A (surface-only $0$--$15\,\%$, delayed $5$--$30\,\%$, volumetric predictions $50$--$65\,\%$), but no prediction helps on Elastosil ($0$--$15\,\%$ against $95$ and $65\,\%$ on the true tissue), the softest specimen and the one with the largest prediction error (Table~\ref{tab:accuracy}).
Constant velocity and the proposed prediction are equal on eight of the eleven comparisons.
The standoff scan cannot be posed on Silicone~40A twisting (surface detected over $57\,\%$ of its best row, below the required $60\,\%$).
Fig.~\ref{fig:planning-tasks} shows one trial per specimen and task.

\subsection{Check against surface markers}
\label{app:markers}
The subsurface task scores against registration-tracked points.
A silicone slab with three circular cut-outs in its surface gives a truth detected independently of registration.
The task is to reach and hold $4$ voxels above one marker while the phantom moves (Table~\ref{tab:markers}).
The markers move only $0.9$ voxels over the delay, so every belief succeeds at the $3$-voxel tolerance, but the prediction lowers the hold error from $1.62$ to $1.41$ voxels ($p = 0.001$, constant velocity $1.31$).
The slab also shows the limit of intensity registration. Smooth and nearly textureless, it lets registration-tracked markers drift by about as much as the markers move ($6.4$ voxels after $5.5$), whereas on the textured \emph{ex vivo} tissue the registration ceiling is $0.25$--$0.63$ voxels (Table~\ref{tab:accuracy}).
Registration-tracked truth therefore presumes textured tissue, and this phantom is not used for any other result.

\end{document}